\documentclass[sigconf,nonacm]{acmart}

\AtBeginDocument{%
  }

\setcopyright{none}
\usepackage{threeparttable}
\usepackage{multirow}
\usepackage{adjustbox}
\usepackage{booktabs} 
\usepackage{xcolor}
\usepackage{enumitem}

\usepackage{amsmath}
\usepackage{subcaption}

\begin{document}

\title[TempusRADAR]{TempusRADAR: Exploiting Multi-View Complementarity by Inferring Target–Forecast Geometry for Time Series Forecasting}
 \author{Lin Zhang}
 \orcid{0009-0002-3375-2981}
 \affiliation{%
   \department{School of Finance}
   \institution{Southwestern University of Finance and Economics}
   \city{Chengdu}
   \state{Sichuan}
   \country{China}
 }
 \email{1230202j1001@smail.swufe.edu.cn}

 \author{Qing Li}
 \authornote{Corresponding authors: Qing Li (liq\_t@swufe.edu.cn) and Jingmei Zhao (zhaojingmei@swufe.edu.cn).}
 \orcid{0000-0002-3209-0149}
 \affiliation{%
  \department{School of Management Science and Engineering}
  \institution{Southwestern University of Finance and Economics}
  \city{Chengdu}
  \state{Sichuan}
  \country{China}
 }
 \email{liq_t@swufe.edu.cn}

 \author{Jingmei Zhao}
 \authornotemark[1]
 \orcid{0000-0003-4436-3308}
 \affiliation{
  \department{School of Finance}
   \institution{Southwestern University of Finance and Economics}
   \city{Chengdu}
   \state{Sichuan}
   \country{China}
  }
  \email{zhaojingmei@swufe.edu.cn}

\author{Rui Cheng}
\affiliation{%
  \department{School of Finance}
  \institution{Southwestern University of Finance and Economics}
  \city{Chengdu}
  \state{Sichuan}
  \country{China}
}
\email{chengrui@swufe.edu.cn}

\renewcommand{\shortauthors}{Zhang et al.}

\begin{abstract}
Multivariate time series in web-scale systems exhibit diverse temporal patterns, motivating the use of complementary structural views for forecasting.
However, existing methods typically aggregate view-specific forecasts through predefined rules, such as selection, convex weighting, or residual correction, each favoring particular target--forecast configurations.
In multi-view forecasting, the target may lie \emph{near, between, or beyond} these forecasts, so a prescribed aggregation behavior can limit how multi-view diversity translates into forecasting gains.
We characterize target--forecast geometry to formalize these diverse configurations and propose \textbf{TempusRADAR}, a framework that explicitly infers this geometry for adaptive aggregation of multi-view forecasts.
TempusRADAR preserves position-aligned macro and dynamic responses as heterogeneous evidence to estimate a conditional target distribution.
Geometry-guided supervision directs probability mass toward the target's relative region, and the final forecast is obtained through an expectation-based readout.
Experiments across seven benchmarks demonstrate strong forecasting performance, while ablations and controlled analyses validate the proposed framework's effectiveness in exploiting multi-view complementarity.

\end{abstract}



\maketitle

\section{Introduction}

\begin{figure}[!t]
    \centering

    \begin{subfigure}{\linewidth}
        \centering
        \includegraphics[width=0.95\linewidth]
        {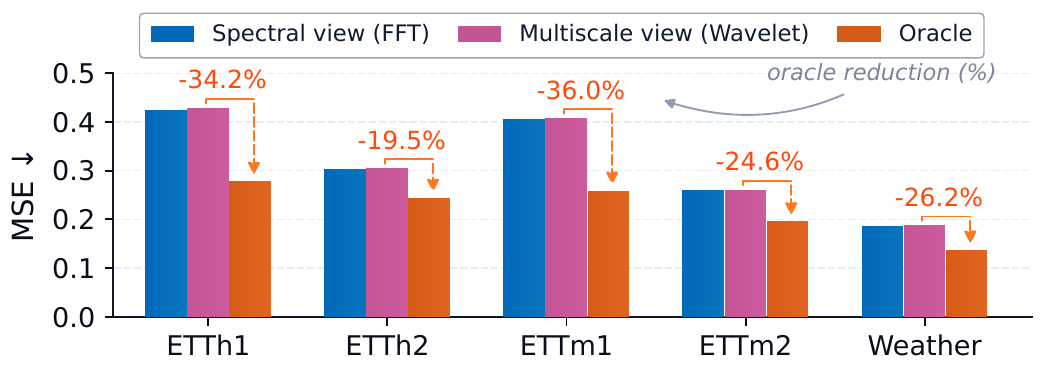}
        \caption{Multi-view predictive complementarity.}
        \label{fig:motivation_a}
    \end{subfigure}

    \vspace{2pt}

    \begin{subfigure}{\linewidth}
        \centering
        \includegraphics[width=0.92\linewidth]
        {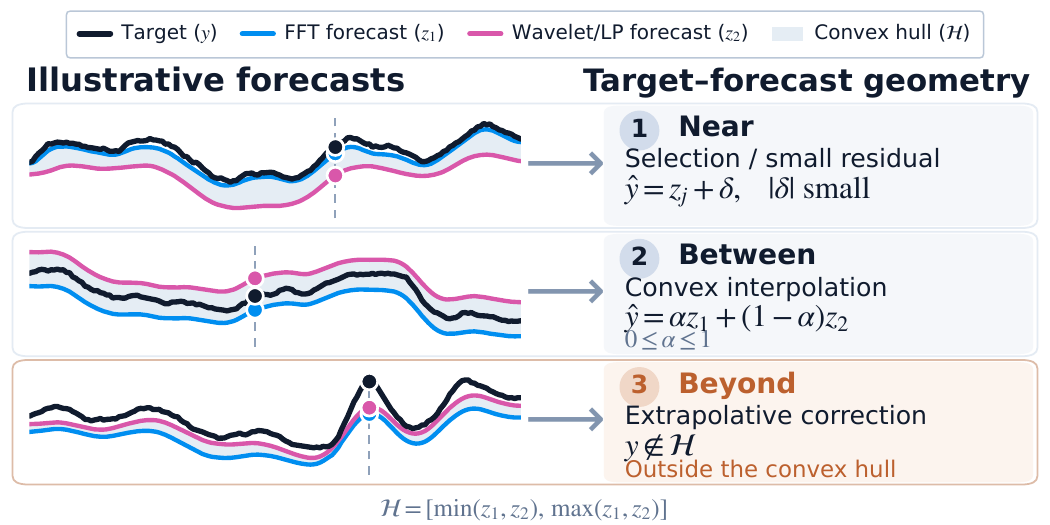}
        \caption{Target–Forecast Geometry.}
        \label{fig:motivation_b}
    \end{subfigure}

    \vspace{2pt}

    \begin{subfigure}{\linewidth}
        \centering
        \includegraphics[width=0.95\linewidth]
        {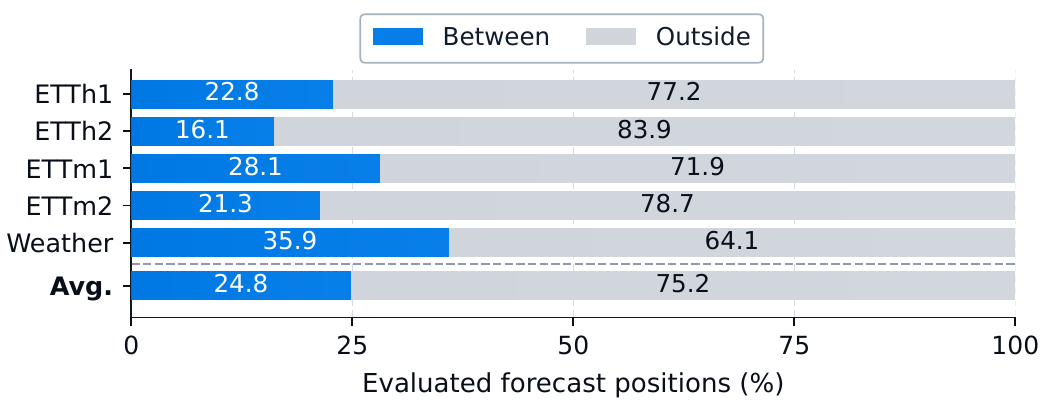}
        \caption{Distribution of target--forecast geometry.}
        \label{fig:motivation_c}
    \end{subfigure}

    \caption{
    Multi-view complementarity and target--forecast geometry.
    \textbf{(a)} A hindsight oracle selects the forecast closest to ground truth at each position, reducing MSE by 19.5--36.0\% over the better fixed view.
    \textbf{(b)} Our definition of target--forecast geometry: near, between, and beyond.
    \textbf{(c)} Proportion of ground-truth targets within the interval spanned by the two view-specific forecasts.
    Details in Section~\ref{sec:complementarity_diagnosis}.
    }

    \Description{
    Three-panel diagnostic of multi-view forecasting.
    Panel (a) displays grouped MSE bars for spectral
    and multiscale forecasts and a pointwise oracle
    across five datasets.
    Panel (b) shows three illustrative target trajectories
    positioned near, between, or beyond two forecast
    trajectories and their associated aggregation behaviors.
    Panel (c) shows stacked bars of between and outside
    rates across five datasets and their average.
    }

    \label{fig:motivation}
\end{figure}

Web-scale systems, such as cloud data centers, large-scale content delivery networks, and distributed cloud infrastructures, continually generate massive multivariate time series with heterogeneous temporal patterns like trends, periodicities, and localized fluctuations through continuous network monitoring and performance telemetry~\cite{
papagiannaki2005backbone,duc2025cdn,gao2026omcr}.
This temporal heterogeneity motivates representational diversity,
as different temporal structures offer complementary
predictive information.
To exploit this diversity, recent forecasting methods
have explored several representative structural views.
Time-domain smoothing or decomposition methods, such as XPatch, Autoformer, and TimeMixer~\cite{stitsyuk2025xpatch,wu2021autoformer,wang2023timemixer,zeng2023transformers}, attenuate local transient fluctuations to isolate macro trends; 
frequency-domain approaches, such as FreTS, Amplifier, and TimesNet~\cite{yi2023frequencydomain,fei2025amplifier,wu2023timesnet}, preserve dominant spectral components to capture long-range periodic structures; 
and wavelet-based multiscale techniques, such as FEDformer and WaveletMixer~\cite{zhou2022fedformer,zhang2025waveletmixer}, leverage multi-resolution representations to enhance the separability of low-frequency and localized components.

Different structural views naturally yield diverse forecasts,
echoing a central principle of ensemble learning:
predictive gains depend on both individual accuracy
and forecast diversity~\cite{krogh1994neural,breiman1996bagging}.
Unlike bagging, which induces diversity through data resampling,
structural views offer diversity through distinct representations
of the same time series.
To assess its potential for multi-view aggregation,
we conduct a controlled diagnostic across long-term forecasting
benchmarks, varying only the input structural representation
while keeping the predictor architecture and training protocol fixed.
As shown in Figure~\ref{fig:motivation_a},
the two views achieve comparable overall errors,
yet a retrospective pointwise oracle selecting the closer forecast
reduces MSE by 19.5--36.0\% relative to the better fixed view.
Despite their comparable overall accuracy, the substantial gains from retrospective pointwise oracle selection reveal considerable potential arising from their complementary predictive strengths.

However, existing multi-view forecasting methods do not necessarily translate such predictive complementarity into forecasting gains.
Current approaches typically rely on predefined aggregation rules, such as hard selection, adaptive convex weighting, or residual correction around a primary view. 
For instance, WFTNet adaptively combines Fourier and wavelet
representations~\cite{liu2023wftnet}, while ATFNet dynamically
weights time- and frequency-domain forecasts~\cite{ye2024atfnet};
GFMixer models a primary temporal structure and uses incremental
information from a secondary view for residual
correction~\cite{Lin2026GFMixer}.
Despite their adaptability, these mechanisms
do not explicitly account for a crucial factor:
where the target lies relative to view-specific forecasts.
We formalize this relationship as
\emph{target--forecast geometry}.
As illustrated in Figure~\ref{fig:motivation_b}, the target may lie:
\begin{itemize}[
    leftmargin=*,
    topsep=2pt,
    itemsep=1pt,
    parsep=0pt,
    partopsep=0pt
]
    \item \textbf{Near:}
    The target lies close to one view's forecast,
    so selection or a small residual correction may suffice.

    \item \textbf{Between:}
    The target lies within the convex hull of the
    view-specific forecasts, allowing convex aggregation
    to interpolate toward the target.

    \item \textbf{Beyond:}
    The target lies outside the convex hull of the
    view-specific forecasts (an \emph{outside-hull}
    configuration), making the target unreachable through selection or convex aggregation.
\end{itemize}

Indeed, only 24.8\% of targets, on average across benchmarks,
fall within the convex hull of view-specific forecasts,
as shown in Figure~\ref{fig:motivation_c}.
Even optimally chosen convex weights cannot reach the remaining
targets, while residual correction still presupposes
primary--secondary roles for the views.
These findings expose the limitations of predefined aggregation
rules under varying target--forecast geometry.

These observations suggest that effective multi-view aggregation
requires inferring where the target is likely to lie
relative to view-specific forecasts,
a relationship we term \textbf{target--forecast geometry}.
We propose \textbf{TempusRADAR},
a geometry-guided distributional framework
for adaptive multi-view aggregation.
Much like radar locating a target from multiple signals,
TempusRADAR treats position-aligned view-specific predictions
as heterogeneous evidence to estimate a conditional target distribution.
Crucially, we turn target--forecast geometry
into an explicit learning signal:
the geometric relationship between the true target
and view-specific forecasts provides direct supervision
for concentrating probability mass in the appropriate region
(near a forecast, between forecasts, or beyond their range).
The final prediction is obtained by taking the expectation
of the learned distribution.
Thus, TempusRADAR learns where the target is likely to lie,
rather than prescribing how the forecasts must be combined.

The main contributions of this work are summarized as follows:
\begin{itemize}

      \item \textbf{Geometric Diagnosis and Perspective.}
    We reveal substantial pointwise complementarity among
    structural views and formalize the target's position
    relative to view-specific forecasts as
    \textbf{target--forecast geometry}.
    This perspective exposes the geometry-dependent
    limitations of predefined aggregation rules.

    \item \textbf{The TempusRADAR Framework.}
    We propose \textbf{TempusRADAR}, which treats position-aligned
    macro and dynamic responses across structural views
    as heterogeneous evidence for conditional target
    distribution inference.
    Explicit geometry supervision guides probability mass
    toward the target's relative region,
    enabling adaptive aggregation.

\item \textbf{Performance and Geometric Insights.}
    Across seven benchmarks, TempusRADAR ranks among the top two methods in 12 of 14 dataset–metric comparisons. 
    Ablations and controlled diagnostics support target--forecast geometry as a useful supervision signal for exploiting heterogeneous evidence, with benefits in both forecasting accuracy and regional probability reliability.

\end{itemize}

\section{Related Work}

\paragraph{Single-View Representations and Diversity.}

Long term time series forecasting relies heavily on effective
temporal representations.
Early innovations focused on capturing temporal structures within specific functional views: 
time-domain decomposition isolates smooth macro trends
and local fluctuations~\cite{wu2021autoformer,zeng2023transformers,stitsyuk2025xpatch};
spectral and frequency-domain methods extract global
periodicities and dominant energy distributions~\cite{yi2023frequencydomain,wu2023timesnet,fei2025amplifier};
and multiscale or wavelet transforms project series
into localized time-frequency sub-bands~\cite{zhou2022fedformer}.
While these methods demonstrate the value of diverse
structural representations, reliance on a single view
may leave complementary temporal information underutilized.
Echoing ensemble learning's emphasis on predictive diversity,
subsequent research has explored two directions:
intra-view multiscale integration and multi-view aggregation.

\paragraph{Intra-View Multiscale Integration.}

One direction exploits representation diversity
across temporal scales, periods, or resolution levels
within a shared representation framework.
For instance, TimeMixer propagates trend and seasonal patterns across multiple downsampled sampling scales~\cite{wang2023timemixer}; TimesNet transforms 1D series into 2D spaces based on multiple primary frequencies~\cite{wu2023timesnet}; and WaveletMixer aggregates multiresolution sub-bands across different decomposition levels~\cite{zhang2025waveletmixer}. 
Although these approaches successfully demonstrate the effectiveness of exploiting
diversity within the same structural representations, 
they remain vulnerable to shared systematic biases and do not directly address how to aggregate predictions
from heterogeneous structural views.

\paragraph{Multi-View Aggregation.}

Another direction exploits complementary information
across heterogeneous structural views.
WFTNet adaptively balances Fourier and wavelet patterns~\cite{liu2023wftnet},
while ATFNet weights time- and frequency-domain forecasts
according to input periodicity~\cite{ye2024atfnet}.
TFKAN integrates specialized time- and frequency-domain
KAN pathways~\cite{kui2026tfkan},
whereas GFMixer combines Fourier-aware representations
with temporal-gradient information through
residual correction~\cite{Lin2026GFMixer}.
Despite their differing architectures, these methods
rely on predefined mechanisms for integrating views
without explicitly modeling target--forecast geometry.
In contrast, TempusRADAR infers this geometry
to guide distributional multi-view aggregation.

\section{Method}
\label{sec:method}

\begin{figure*}[!t]
    \centering
    \includegraphics[width=\textwidth]{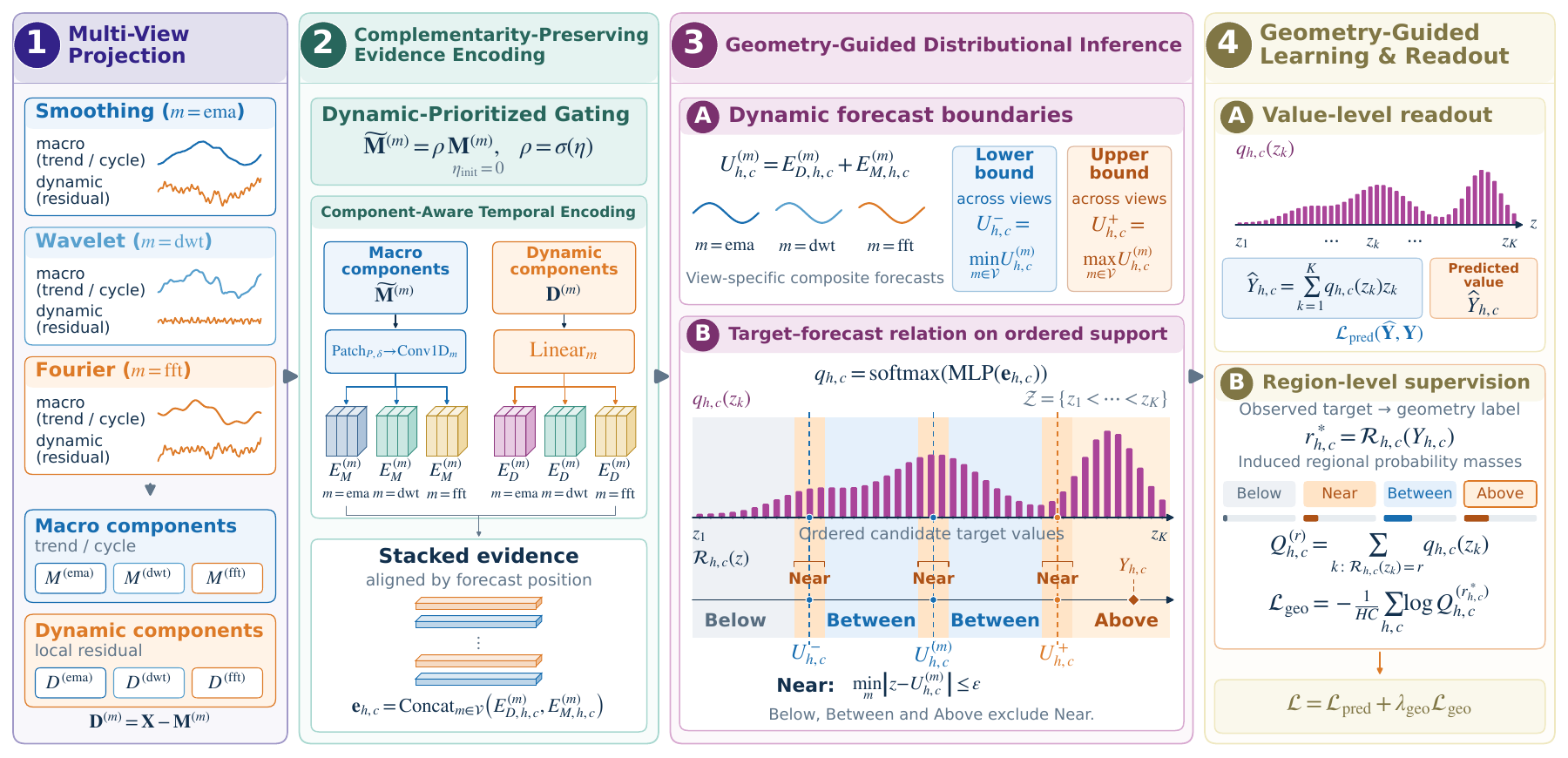}
    \caption{
    The overall architecture of TempusRADAR.
    }
    \label{fig:method}
\end{figure*}

Given a multivariate historical batch $\mathbf{X} \in \mathbb{R}^{B \times L \times C}$ with batch size $B$, lookback length $L$, and $C$ variates, our objective is to predict the future sequence $\mathbf{Y} \in \mathbb{R}^{B \times H \times C}$ over a forecasting horizon $H$. 
For notational simplicity, the batch dimension $B$ is omitted in subsequent formulations where context permits.

\subsection{Multi-View Projection}
\label{sec:Multi-View Projection}

Different structural operators impose distinct, biased observations on the same temporal evolution process. To achieve comprehensive coverage without redundant overhead, we select three canonical structural views with clear inductive biases widely adopted in time series forecasting: $\mathcal{V} = \{\mathrm{ema}, \mathrm{dwt}, \mathrm{fft}\}$, representing the time-domain smoothing, wavelet multi-resolution, and global spectral views, respectively. 

Specifically, for any view $m \in \mathcal{V}$, we project the input $\mathbf{X}$ into a macro evolution component $\mathbf{M}^{(m)}$ and a residual local dynamic component $\mathbf{D}^{(m)}$:
\begin{equation}
\begin{aligned}
\mathbf{M}^{(\mathrm{ema})} &= \operatorname{Smooth}_{\alpha,\beta}(\mathbf{X}), \\
\mathbf{M}^{(\mathrm{dwt})} &= \operatorname{iDWT}\left(\operatorname{DWT}_{J}(\mathbf{X}) \odot \mathbf{S}_{\text{low}}\right), \\
\mathbf{M}^{(\mathrm{fft})} &= \operatorname{irFFT}\left(\mathcal{P}_{K_f}\left(\operatorname{rFFT}(\mathbf{X})\right)\right), \\
\mathbf{D}^{(m)} &= \mathbf{X} - \mathbf{M}^{(m)}, \quad \forall m \in \mathcal{V},
\end{aligned}
\label{eq:multi_view_projection}
\end{equation}
where all operators act independently along the temporal dimension $L$. Here, $\operatorname{Smooth}_{\alpha,\beta}$ represents the double exponential smoothing operator, $\operatorname{DWT}_J$ and $\operatorname{iDWT}$ denote the $J$-level Discrete Wavelet Transform and its inverse with $\mathbf{S}_{\text{low}}$ retaining only the level-$J$ approximation coefficients, and $\mathcal{P}_{K_f}$ retains only the top-$K_f$ frequency modes with the largest amplitudes.
The macro components $\mathbf{M}^{(m)}$ capture coarse-grained trends with high signal energy, whereas the local dynamic components $\mathbf{D}^{(m)}$ reflect view-specific blind spots, serving as key sources of heterogeneous evidence.
 
Together, these operators capture complementary
temporal structures, ranging from smooth trends
and localized multiscale variations to global periodicities.
Their parameter-free design provides diverse structural
evidence without introducing learnable decomposition modules,
striking a balance between complementary coverage and model simplicity.
Further discussion of view selection trade-off is provided in Sec~\ref{sec:accuracy_latency}.

\subsection{Complementarity-Preserving Evidence Encoding}
\label{sec:dual_evidence_views}

Structural diversity alone does not guarantee that
complementary information is preserved during encoding.
Two potential risks arise:
\textbf{(a) Macro dominance.}
Shared high-energy macro patterns may overshadow
view-specific residual dynamics, leading to
premature cross-view homogenization~\cite{fei2025amplifier}.
\textbf{(b) Structural distortion.}
Nonlinear transformations may distort
phase-sensitive temporal structures~\cite{Lin2026GFMixer}.
We address these challenges and preserve structural diversity during encoding
through \emph{dynamic-prioritized gating}, which regulates the contribution of macro components, and \emph{component-aware temporal encoding}, which tailors the temporal mapping to each component.

\paragraph{Dynamic-Prioritized Gating.}
To counteract macro dominance, we enforce an adaptive learning curriculum that prioritizes high-variance local dynamics $\mathbf{D}^{(m)}$ while dynamically modulating macro components $\mathbf{M}^{(m)}$:
\begin{equation}
\widetilde{\mathbf{M}}^{(m)} = \rho \cdot \mathbf{M}^{(m)}, \quad \text{where } \rho = \sigma(\eta), \; \eta_{\text{init}} = 0,
\label{eq:dynamic_gating}
\end{equation}
where $\sigma(\cdot)$ is the sigmoid function, and $\eta$ is a learnable scalar.
The gate initially attenuates macro responses, encouraging the encoder to exploit view-specific residual dynamics.

\paragraph{Component-Aware Temporal Encoding.}

We employ dedicated, parameter-efficient temporal operators that align with the intrinsic mathematical nature of macro and dynamic representations:
\begin{equation}
\begin{aligned}
\mathbf{E}_M^{(m)} &= \operatorname{Conv1D}_m \left( \operatorname{Patch}_{P,\delta} \left( \widetilde{\mathbf{M}}^{(m)} \right) \right) \in \mathbb{R}^{H \times C}, \\
\mathbf{E}_D^{(m)} &= \operatorname{Linear}_m \left( \mathbf{D}^{(m)} \right) \in \mathbb{R}^{H \times C},
\end{aligned}
\label{eq:component_encoding}
\end{equation}
where $\operatorname{Patch}_{P,\delta}(\cdot)$ partitions the input sequence into overlapping temporal segments of length $P$ with stride $\delta$. 
Specifically, the 1D convolution over patched macro trends
$\widetilde{\mathbf{M}}^{(m)}$ captures local continuity and smooth
momentum across temporal windows. Conversely, the direct linear
projection applied to dynamic components $\mathbf{D}^{(m)}$ maps
them to the forecasting horizon without introducing additional
nonlinear transformations~\cite{stitsyuk2025xpatch,wu2021autoformer,wang2023timemixer,zeng2023transformers}.
Finally, rather than collapsing view-specific responses
through predefined aggregation rules, \textbf{TempusRADAR} treats $\mathcal{E}^{(m)} = \left( \mathbf{E}_M^{(m)}, \, \mathbf{E}_D^{(m)} \right)$ as heterogeneous evidence providers, shifting the paradigm toward explicitly modeling the target--forecast geometry.

\subsection{Geometry-Guided Distributional Inference}
\label{sec:geometry_guided_forecasting}

We use the encoded evidence to jointly model target values and their geometric relations to view-specific forecasts.
At each forecast position $(h,c)$, we collect the component-wise outputs into
\begin{equation}
\mathbf e_{h,c}
=
\operatorname{Concat}_{m\in\mathcal V}
\left(
E_{D,h,c}^{(m)},E_{M,h,c}^{(m)}
\right)
\in\mathbb R^{2|\mathcal V|}.
\label{eq:evidence_stack}
\end{equation}
This position-aligned vector conditions a target distribution whose probability mass also determines the predicted target--forecast geometry.

To establish a geometric reference,
we recover the composite forecast of each view as
$U_{h,c}^{(m)}
=E_{D,h,c}^{(m)}+E_{M,h,c}^{(m)}$.
These forecasts define a position-dependent interval:
\begin{equation}
U_{h,c}^-=\min_{m\in\mathcal V}U_{h,c}^{(m)},
\qquad
U_{h,c}^+=\max_{m\in\mathcal V}U_{h,c}^{(m)}.
\label{eq:dynamic_bounds}
\end{equation}

To support flexible geometry modeling, we adopt the discrete-support distributional framework~\cite{bellemare2017distributional,kong2026interPDN}, defining an ordered value support $\mathcal Z=\{z_1<z_2<\cdots<z_K\}$. 
This discrete support acts as a flexible probabilistic vehicle that enables the model to assign probability mass to candidate target values.

Crucially, target--forecast geometry provides explicit
supervision for adaptively allocating probability mass
within or beyond the view-defined interval
$[U_{h,c}^-, U_{h,c}^+]$.
The geometric meaning of a support value
depends on its position relative to the current forecasts.
Let
$d_{h,c}(z)=\min_{m\in\mathcal V}|z-U_{h,c}^{(m)}|$.
We define the target--forecast relation
$\mathcal R_{h,c}(z)$ as
\begin{equation}
\mathcal R_{h,c}(z)=
\begin{cases}
\text{Near},
& d_{h,c}(z)\leq\varepsilon,\\
\text{Between},
& d_{h,c}(z)>\varepsilon,\;
  U_{h,c}^-<z<U_{h,c}^+,\\
\text{Below},
& d_{h,c}(z)>\varepsilon,\;
  z<U_{h,c}^-,\\
\text{Above},
& d_{h,c}(z)>\varepsilon,\;
  z>U_{h,c}^+,
\end{cases}
\label{eq:spatial_relation}
\end{equation}
where $\varepsilon>0$ specifies
the neighborhood of individual view forecasts.
This partition operationalizes the
near, between, and beyond configurations
of target--forecast geometry,
with the beyond region further divided
into below and above.
View-specific proximity remains distinguishable
through the position-aligned evidence.
Consequently, the same support value can have
different geometric meanings across forecasting positions.

\paragraph{Conditional Target Distribution.}

While the geometric reference characterizes
where a candidate target lies relative to
view-specific forecasts,
the aligned evidence $\mathbf e_{h,c}$
is used to infer how likely each candidate value is.
Specifically, a lightweight network produces
a conditional distribution over $\mathcal Z$:
\begin{equation}
\begin{aligned}
\boldsymbol{\ell}_{h,c}
&=
\operatorname{MLP}(\mathbf e_{h,c})
\in\mathbb R^K,\\
q_{h,c}(z_k)
&=
\frac{\exp(\ell_{h,c,k})}
{\sum_{j=1}^{K}\exp(\ell_{h,c,j})}.
\end{aligned}
\label{eq:support_distribution}
\end{equation}
Here, $q_{h,c}(z_k)$ represents the probability
assigned to candidate target value $z_k$
conditioned on the multi-view evidence.
This shifts multi-view aggregation from predefined forecast combination to evidence-conditioned target inference.

\paragraph{Geometry-Guided Supervision.}

Defining geometric regions alone does not ensure
that the inferred distribution reflects
target--forecast geometry, as point prediction
loss constrains only its expectation.
We therefore introduce explicit supervision
over regional probability allocation.

For each region
$r\in\mathcal G
=\{\text{Near},\text{Between},\text{Below},\text{Above}\}$,
the induced regional probability is
\begin{equation}
Q_{h,c}^{(r)}
=
\sum_{k:\mathcal R_{h,c}(z_k)=r}
q_{h,c}(z_k).
\label{eq:region_prob}
\end{equation}
Thus, $Q_{h,c}^{(r)}$ represents
the probability that the target belongs
to geometric region $r$
relative to the view-specific forecasts.

During training, the observed target $Y_{h,c}$
provides a geometry-derived supervision label:
\begin{equation}
r_{h,c}^{*}
=
\mathcal R_{h,c}(Y_{h,c}).
\label{eq:geometry_label}
\end{equation}
This label is obtained directly from
the target--forecast relation,
without additional region annotations.

We encourage probability mass to concentrate
in the target's geometric region through
\begin{equation}
\mathcal L_{\mathrm{geo}}
=
-\frac{1}{HC}
\sum_{h=1}^{H}\sum_{c=1}^{C}
\log Q_{h,c}^{(r_{h,c}^{*})}.
\label{eq:geometry_loss}
\end{equation}
This loss explicitly aligns regional probability
allocation with the observed target--forecast geometry.

The final point forecast is obtained
as the expectation of the learned distribution:
\begin{equation}
\widehat Y_{h,c}
=
\sum_{k=1}^{K}q_{h,c}(z_k)z_k.
\label{eq:expectation_readout}
\end{equation}
We jointly optimize
\begin{equation}
\mathcal L
=
\mathcal L_{\mathrm{pred}}
+
\lambda_{\mathrm{geo}}\mathcal L_{\mathrm{geo}},
\label{eq:joint_loss}
\end{equation}
where $\mathcal L_{\mathrm{pred}}$ measures the error
between $\widehat{\mathbf Y}$ and $\mathbf Y$,
and $\lambda_{\mathrm{geo}}>0$ balances the objectives.
The geometric objective supervises regional probability
allocation, while the prediction objective constrains
the distribution's expected value.
At inference, both the target distribution and its
induced regional probabilities are computed
from the encoded evidence without access
to future targets.

\subsection{Main Theoretical Foundation of TempusRADAR}
\label{sec:theoretical_foundation}

We characterize two restrictions of forecast-only convex
aggregation under squared-error loss. Fix the evidence encoder
and consider a scalar forecasting position, omitting $(h,c)$.
Let $\mathbf e$ be the aligned macro--dynamic evidence and
$\mathbf u=T(\mathbf e)$ the composite forecasts under a
measurable mapping $T$, where
$u^{(m)}=E_D^{(m)}+E_M^{(m)}$.
Write $\mathcal C(\mathbf u)=[\min_m u^{(m)},\max_m u^{(m)}]$ and
\begin{equation}
\mu_e=\mathbb E[Y\mid\mathbf e],
\qquad
\mu_u=\mathbb E[Y\mid\mathbf u].
\label{eq:theory_bayes_targets}
\end{equation}

\begin{theorem}[Dual-Bottleneck Risk Decomposition]
\label{thm:dual_bottleneck}
Assume $\mathbb E[Y^2+\|\mathbf u\|_2^2]<\infty$.
Let $R_{\mathrm{ev}}^*$ be the infimum squared-error risk
among all measurable predictors of $\mathbf e$, and let
$R_{\mathrm{cvx}}^*$ be the infimum risk among convex
aggregations of $\mathbf u$ whose measurable weights
depend only on $\mathbf u$. Then
\begin{equation}
R_{\mathrm{cvx}}^*-R_{\mathrm{ev}}^*
=
\underbrace{\mathbb E[(\mu_e-\mu_u)^2]}_{\Delta_{\mathrm{comp}}}
+
\underbrace{\mathbb E\!\left[
\operatorname{dist}^2(\mu_u,\mathcal C(\mathbf u))
\right]}_{\Delta_{\mathrm{geom}}}.
\label{eq:dual_bottleneck}
\end{equation}
\end{theorem}

The nonnegative term $\Delta_{\mathrm{comp}}$ measures
potential predictive information loss from reducing component-wise
evidence to composite forecasts, whereas $\Delta_{\mathrm{geom}}$
measures the additional risk of restricting the output to
the forecast interval. Importantly, the latter depends on
the conditional mean $\mu_u$: observed outside-hull targets
alone do not imply a positive geometric penalty.
The proof and an extension allowing convex weights to depend
on $\mathbf e$ are in Appendix~\ref{app:dual_bottleneck_proof}.

TempusRADAR instead retains $\mathbf e$ and predicts a
distribution $q$ on a separately specified support
$\mathcal Z=\{z_1<\cdots<z_K\}$.
Its expectation readout $m_q=\sum_k q_kz_k$ can range over
$[z_1,z_K]$, including values outside $\mathcal C(\mathbf u)$
when covered by the support. The corresponding support-induced
risk restriction is characterized in
Appendix~\ref{app:distributional_expressiveness}.

Geometry-guided supervision additionally targets regional
probabilities. Let $G=\mathcal R_{\mathbf u}(Y)$ be the target's
geometric label, $p_r(\mathbf e)=\Pr(G=r\mid\mathbf e)$,
and $Q_r(\mathbf e)=\sum_{k:\mathcal R_{\mathbf u}(z_k)=r}
q_k(\mathbf e)$. Under squared prediction loss, define
$J(q)=\mathbb E[(Y-m_q(\mathbf e))^2-
\lambda_{\mathrm{geo}}\log Q_G(\mathbf e)]$, where
$\lambda_{\mathrm{geo}}>0$. Then
\begin{equation}
\begin{aligned}
J(q)
={}&R_{\mathrm{ev}}^*
+\lambda_{\mathrm{geo}}H(G\mid\mathbf e)\\
&+\mathbb E[(m_q(\mathbf e)-\mu_e)^2]\\
&+\lambda_{\mathrm{geo}}\mathbb E\!\left[
D_{\mathrm{KL}}(p(\mathbf e)\Vert Q(\mathbf e))\right].
\end{aligned}
\label{eq:theory_joint_risk}
\end{equation}
The squared-error objective constrains the conditional mean,
while the geometric logarithmic score constrains regional
probabilities~\cite{gneiting2007strictlyproper}.
If both targets are jointly representable by the support,
minimizing the population objective recovers them both
(Appendix~\ref{app:geometry_scoring_proof}).

\section{Experiments}

\paragraph{Datasets and Metrics.}
We evaluate TempusRADAR on seven widely used long-term time-series forecasting benchmarks: ETTh1, ETTh2, ETTm1, ETTm2, Weather, Electricity, and Traffic~\cite{zhou2021informer,wu2021autoformer,wu2023timesnet}. These datasets cover different sampling frequencies, variable dimensionalities, periodic structures, and local dynamics. We adopt the standard chronological train/validation/test splits~\cite{zhou2021informer,wu2023timesnet} and report mean squared error (MSE) and mean absolute error (MAE) over prediction horizons $H\in\{96,192,336,720\}$.

\paragraph{Baselines.}
We compare TempusRADAR against ten competitive baselines in two categories.
\emph{Multi-view models} include GFMixer~\cite{Lin2026GFMixer},
DeepBooTS~\cite{Liang_Chen_Wang_Wang_Li_2026},
DTAF~\cite{lu2026dtaf}, CFPT~\cite{pmlr-v267-kou25b},
xPatch~\cite{stitsyuk2025xpatch}, and ATFNet~\cite{ye2024atfnet}.
\emph{Multiscale and standard models} include
TimeMixer++~\cite{wang2025timemixer},
CARD~\cite{xue2024card}, DLinear~\cite{zeng2023transformers},
and PatchTST~\cite{nie2023a}.

\paragraph{Implementation Details.}

TempusRADAR is implemented in PyTorch and optimized using Adam with an initial learning rate of $1\times10^{-4}$, a batch size of $128$, and early stopping with a patience of $10$ epochs.
Experiments are conducted on NVIDIA A100-PCIE-40GB GPUs, and results are averaged over three runs with different random seeds.
The main forecasting results of TempusRADAR are averaged
over five random seeds, whose mean and standard deviation are
reported in the training-stability analysis.

\subsection{Main results}
\label{sec:Main results}

\begin{table*}[htbp]
\centering
\caption{Average multivariate long-term forecasting results over prediction lengths $H \in \{96,192,336,720\}$. Averages are computed from the displayed per-horizon results. Best results are in \textbf{bold} and second-best results are \underline{underlined}.}
\label{tab:mainResultsAvg}
\resizebox{\textwidth}{!}{
\begin{tabular}{l*{22}{c}}
\toprule
\textbf{Dataset}
& \multicolumn{2}{c}{\textbf{Ours}}
& \multicolumn{12}{c}{\textbf{Multi-view Models}}
& \multicolumn{8}{c}{\textbf{Multiscale Models and Standard Baselines}} \\
\cmidrule(lr){2-3}\cmidrule(lr){4-15}\cmidrule(lr){16-23}

& \multicolumn{2}{c}{\textbf{TempusRADAR}}
& \multicolumn{2}{c}{\textbf{GFMixer}}
& \multicolumn{2}{c}{\textbf{DeepBooTS}}
& \multicolumn{2}{c}{\textbf{DTAF}}
& \multicolumn{2}{c}{\textbf{CFPT}}
& \multicolumn{2}{c}{\textbf{xPatch}}
& \multicolumn{2}{c}{\textbf{ATFNet}}
& \multicolumn{2}{c}{\textbf{TimeMixer++}}
& \multicolumn{2}{c}{\textbf{CARD}}
& \multicolumn{2}{c}{\textbf{DLinear}}
& \multicolumn{2}{c}{\textbf{PatchTST}} \\

& \multicolumn{2}{c}{\scriptsize (Ours)}
& \multicolumn{2}{c}{\scriptsize (2026)}
& \multicolumn{2}{c}{\scriptsize (2026)}
& \multicolumn{2}{c}{\scriptsize (2026)}
& \multicolumn{2}{c}{\scriptsize (2025)}
& \multicolumn{2}{c}{\scriptsize (2025)}
& \multicolumn{2}{c}{\scriptsize (2024)}
& \multicolumn{2}{c}{\scriptsize (2025)}
& \multicolumn{2}{c}{\scriptsize (2024)}
& \multicolumn{2}{c}{\scriptsize (2023)}
& \multicolumn{2}{c}{\scriptsize (2023)} \\

& MSE & MAE & MSE & MAE & MSE & MAE & MSE & MAE & MSE & MAE & MSE & MAE & MSE & MAE & MSE & MAE & MSE & MAE & MSE & MAE & MSE & MAE \\
\midrule

\textbf{ETTh1}
& \textbf{0.375} & \textbf{0.413}
& \underline{0.398} & 0.422
& 0.431 & 0.433
& 0.399 & \underline{0.418}
& 0.433 & 0.429
& 0.428 & 0.419
& 0.525 & 0.516
& 0.419 & 0.432
& 0.442 & 0.429
& 0.423 & 0.437
& 0.413 & 0.429 \\

\textbf{ETTh2}
& \textbf{0.293} & \textbf{0.358}
& 0.325 & 0.378
& 0.366 & 0.392
& 0.339 & 0.379
& 0.364 & 0.393
& \underline{0.319} & \underline{0.361}
& 0.416 & 0.432
& 0.339 & 0.380
& 0.368 & 0.390
& 0.431 & 0.447
& 0.330 & 0.379 \\

\textbf{ETTm1}
& \underline{0.338} & 0.375
& \textbf{0.334} & \underline{0.372}
& 0.380 & 0.388
& 0.343 & \textbf{0.368}
& 0.374 & 0.393
& 0.377 & 0.384
& 0.388 & 0.403
& 0.369 & 0.378
& 0.382 & 0.383
& 0.357 & 0.379
& 0.351 & 0.381 \\

\textbf{ETTm2}
& \textbf{0.238} & \textbf{0.306}
& \underline{0.248} & 0.312
& 0.273 & 0.315
& 0.253 & \underline{0.308}
& 0.269 & 0.315
& 0.267 & 0.313
& 0.304 & 0.347
& 0.269 & 0.320
& 0.272 & 0.317
& 0.267 & 0.334
& 0.256 & 0.316 \\

\textbf{Weather}
& \textbf{0.220} & \underline{0.259}
& \underline{0.221} & 0.260
& 0.227 & 0.266
& 0.222 & \textbf{0.251}
& 0.240 & 0.267
& 0.232 & 0.261
& 0.246 & 0.280
& 0.226 & 0.262
& 0.239 & 0.265
& 0.249 & 0.300
& 0.226 & 0.264 \\

\textbf{Electricity}
& \textbf{0.155} & \underline{0.251}
& \underline{0.157} & 0.254
& 0.158 & 0.252
& 0.160 & \textbf{0.248}
& 0.164 & 0.259
& 0.179 & 0.264
& 0.161 & 0.257
& 0.165 & 0.253
& 0.168 & 0.258
& 0.212 & 0.300
& 0.216 & 0.318 \\

\textbf{Traffic}
& 0.388 & \underline{0.251}
& \underline{0.379} & 0.257
& \textbf{0.373} & 0.261
& 0.403 & \textbf{0.249}
& 0.470 & 0.289
& 0.499 & 0.279
& 0.403 & 0.279
& 0.416 & 0.264
& 0.453 & 0.282
& 0.434 & 0.295
& 0.390 & 0.264 \\

\bottomrule
\end{tabular}
}
\end{table*}

Table~\ref{tab:mainResultsAvg} summarizes forecasting performance averaged over the four prediction horizons. 
The competitive performance of several multi-view baselines highlights the potential value of heterogeneous predictive views.
TempusRADAR advances this direction substantially and achieves the lowest MSE on five of seven datasets and the lowest MAE on three, ranking among the top two methods in 12 of 14 dataset--metric comparisons.
Notably, it leads on both metrics for ETTh1, ETTh2, and ETTm2, reducing MSE by 5.8\%, 8.2\%, and 4.0\%, respectively, relative to the strongest competing method on each dataset.

\subsection{Ablation Studies}
\label{sec:ablation}

Table~\ref{tab:ablation} evaluates two key design choices of TempusRADAR.
For \emph{complementarity-preserving evidence encoding}, removing dynamic-prioritized gating or replacing component-aware encoding with joint convolution consistently increases errors (e.g., ETTh1 MSE rises from $0.375$ to $0.380$ and $0.395$, respectively), highlighting the importance of preserving heterogeneous macro and dynamic evidence.
For \emph{geometry-guided distributional inference}, both convex gating and direct MLP regression consistently underperform the full model.
Notably, removing geometry supervision while retaining the distributional architecture also increases MSE across all five datasets (e.g., $0.375$ to $0.382$ on ETTh1).
These results suggest that effective multi-view aggregation benefits not only from flexible distributional inference but also from explicit target--forecast geometry supervision.
Further details are provided in Appendix~\ref{app:ablation_details}.

\begin{table}[t]
\centering
\caption{
Ablation results averaged over $H\in\{96,192,336,720\}$.
Best and second-best results are \textbf{bold} and
\underline{underlined}, respectively.
}
\label{tab:ablation}

\begingroup
\small
\setlength{\tabcolsep}{2pt}
\renewcommand{\arraystretch}{1.08}

\resizebox{\columnwidth}{!}{%
\begin{tabular}{@{}llcccccc@{}}
\toprule
& & \multicolumn{2}{c}{\textit{Evidence Encoding}}
& \multicolumn{3}{c}{\textit{Geometry Inference}}
& \textbf{Ours} \\
\cmidrule(lr){3-4}
\cmidrule(lr){5-7}
\cmidrule(l){8-8}

\textbf{Dataset} & \textbf{Metric}
& \textbf{w/o} & \textbf{Joint}
& \textbf{Convex} & \textbf{Direct}
& \textbf{w/o} & \textbf{Full} \\
& & \textbf{Gate} & \textbf{Conv}
& \textbf{Gate} & \textbf{MLP}
& \textbf{Geo} & \textbf{Model} \\
\midrule

\multirow{2}{*}{ETTh1}
& MSE
& \underline{0.380} & 0.395
& 0.392 & 0.410 & 0.382
& \textbf{0.375} \\
& MAE
& \underline{0.418} & 0.423
& 0.420 & 0.436 & 0.419
& \textbf{0.413} \\

\addlinespace[2pt]
\multirow{2}{*}{ETTh2}
& MSE
& \underline{0.297} & 0.302
& 0.301 & 0.304 & 0.299
& \textbf{0.293} \\
& MAE
& \underline{0.360} & 0.366
& 0.367 & 0.365 & 0.361
& \textbf{0.358} \\

\addlinespace[2pt]
\multirow{2}{*}{ETTm1}
& MSE
& \underline{0.341} & 0.344
& 0.346 & 0.349 & 0.342
& \textbf{0.338} \\
& MAE
& \underline{0.378} & 0.381
& \underline{0.378} & 0.380
& \textbf{0.375}
& \textbf{0.375} \\

\addlinespace[2pt]
\multirow{2}{*}{ETTm2}
& MSE
& 0.245 & \underline{0.244}
& \underline{0.244} & 0.246
& \underline{0.244}
& \textbf{0.238} \\
& MAE
& \underline{0.309} & 0.310
& 0.310 & 0.313 & 0.310
& \textbf{0.306} \\

\addlinespace[2pt]
\multirow{2}{*}{Weather}
& MSE
& \underline{0.221} & 0.222
& 0.224 & 0.223
& \underline{0.221}
& \textbf{0.220} \\
& MAE
& \underline{0.260} & 0.261
& 0.264 & 0.265 & 0.262
& \textbf{0.259} \\

\bottomrule
\end{tabular}%
}

\endgroup
\end{table}

\subsection{Diagnosing Multi-View Complementarity}
\label{sec:complementarity_diagnosis}

\paragraph{Controlled setup.}
We conduct a controlled diagnostic to examine cross-view predictive complementarity and its relationship to target--forecast geometry.
Using XPatch as the common predictor, we vary only the input structural representation: FFT top-$k$ filtering provides a spectral view, while wavelet-based smoothing provides a multiscale view.
The predictor architecture, input and forecast lengths, training objective, and training configuration are otherwise identical.
The resulting view-specific forecasts are denoted by $\hat{\mathbf{Y}}^{(s)}$ and $\hat{\mathbf{Y}}^{(w)}$.

\paragraph{Pointwise Complementarity.}
We quantify predictive complementarity through a retrospective oracle that selects the closer view-specific forecast at each test position $i=(n,h,c)$:
\begin{equation}
v_i^\star=\arg\min_{v\in\{s,w\}}|\widehat Y_i^{(v)}-Y_i|,
\quad
\widehat Y_i^{\mathrm{oracle}}=\widehat Y_i^{(v_i^\star)}.
\label{eq:view_oracle}
\end{equation}
We evaluate both view-specific forecasts and the selected forecast using MSE and MAE.
The oracle uses observed targets solely for diagnosis and is unavailable at inference.

\paragraph{Target--Forecast Geometry.}
While oracle selection reveals predictive complementarity, it does not establish whether such complementarity can be fully exploited.
For convex aggregation, let
$\widehat Y_i^-=\min_v\widehat Y_i^{(v)}$
and
$\widehat Y_i^+=\max_v\widehat Y_i^{(v)}$
denote the bounds of the view-specific forecasts at position $i$.
The minimum squared error attainable by any convex aggregation, even with target-aware weights, is exactly

\begin{equation}
\min_{\alpha\in[0,1]}
\left(Y_i-\alpha\widehat Y_i^{(s)}-(1-\alpha)\widehat Y_i^{(w)}\right)^2
=
\operatorname{dist}^2\left(Y_i,[\widehat Y_i^-,\widehat Y_i^+]\right).
\label{eq:convex_geometry_limit}
\end{equation}
This identity establishes a geometric distinction:
when the target lies between the forecasts, exact recovery is theoretically attainable through interpolation;
when it lies outside their interval, even the optimal convex combination incurs a nonzero error and reduces to selecting the nearer boundary forecast.

We therefore measure the \emph{between rate}, the proportion of forecast positions where
$\widehat Y_i^-\leq Y_i\leq\widehat Y_i^+$.
Let $\mathcal{I}$ denote all evaluated positions.
We compute the \emph{between rate} as
\begin{equation}
r_{\mathrm{between}}
=
\frac{1}{|\mathcal I|}
\sum_{i\in\mathcal I}
\mathbb I\!\left[
\widehat Y_i^- \le Y_i \le \widehat Y_i^+
\right].
\end{equation}
Here, \emph{between} denotes interval inclusion, including near-forecast targets, rather than the finer geometric partition used for supervision.

\begin{table}[t]
\centering
\caption{
Controlled diagnosis of cross-view complementarity and target--forecast geometry, averaged over forecasting horizons.
Oracle denotes retrospective pointwise selection.
Between (\%) measures interval inclusion, including near-forecast targets, rather than the finer geometric regions used for supervision.
}
\label{tab:cross_view_diagnosis}

\begingroup
\small
\setlength{\tabcolsep}{2pt}
\renewcommand{\arraystretch}{1.08}

\resizebox{\columnwidth}{!}{%
\begin{tabular}{@{}l*{7}{c}@{}}
\toprule
& \multicolumn{3}{c}{MSE $\downarrow$}
& \multicolumn{3}{c}{MAE $\downarrow$}
& \multirow{2}{*}{\shortstack[c]{Between\\(\%)}} \\
\cmidrule(lr){2-4}
\cmidrule(lr){5-7}
Dataset & FFT & Wavelet & Oracle
        & FFT & Wavelet & Oracle & \\
\midrule
ETTh1
& 0.424 & 0.429 & \textbf{0.279}
& 0.435 & 0.443 & \textbf{0.331} & 22.8 \\

ETTh2
& 0.303 & 0.305 & \textbf{0.244}
& 0.360 & 0.360 & \textbf{0.303} & 16.1 \\

ETTm1
& 0.405 & 0.408 & \textbf{0.259}
& 0.415 & 0.419 & \textbf{0.306} & 28.1 \\

ETTm2
& 0.260 & 0.261 & \textbf{0.196}
& 0.317 & 0.318 & \textbf{0.254} & 21.3 \\

Weather
& 0.187 & 0.188 & \textbf{0.138}
& 0.228 & 0.228 & \textbf{0.168} & 35.9 \\

\midrule
Avg.
& 0.316 & 0.318 & \textbf{0.223}
& 0.351 & 0.354 & \textbf{0.272} & 24.8 \\
\bottomrule
\end{tabular}%
}

\endgroup
\end{table}

\paragraph{Diagnostic results and Findings.}
As shown in Table~\ref{tab:cross_view_diagnosis}, the two structural views achieve comparable average MSE (0.316 vs. 0.318), whereas oracle selection reduces it to 0.223, yielding improvements of 19.5--36.0\% over the better fixed view across datasets.
However, only 24.8\% of targets lie within the view-defined forecast interval on average.
The remaining 75.2\% fall outside the convex hull, where even hindsight-optimal convex aggregation cannot exactly recover the target.
These findings distinguish predictive complementarity from geometric reachability, motivating TempusRADAR to infer target--forecast geometry from heterogeneous evidence rather than prescribe a fixed aggregation rule.

\subsection{Beyond Accuracy: Learning Target--Forecast Geometry}
\label{sec:Geometric_diagnosis}

Discrete-support distributions and expectation-based readouts
have been explored in distributional learning and time series
forecasting~\cite{bellemare2017distributional,kong2026interPDN}.
A central question in distribution-based forecasting is whether
explicitly modeling probability distributions is merely an
over-engineered surrogate for standard point prediction,
or if it genuinely provides a deeper understanding of
target--forecast relationships.
Minimizing MSE constrains the distribution's expectation,
but leaves its probability allocation across Near, Between,
and Beyond regions underdetermined.
Indeed, different distributions can yield identical point
predictions while encoding fundamentally different
target--forecast relations.
This raises a key question:
\emph{Does explicit geometry supervision in TempusRADAR capture
relational information that point prediction loss alone
cannot identify?}
To investigate, we compare MSE-only training against MSE
with geometry supervision under identical, frozen multi-view
evidence and matched distributional architectures.

\paragraph{Controlled Setup and Evaluation Metrics.}
To isolate the effect of geometry supervision, we freeze
the multi-view evidence encoder and train identical
distributional heads with matched initializations and
minibatch orders.
The two settings differ only in their objectives:
MSE alone versus MSE with geometry supervision.
We conduct this diagnostic on ETTh1 with $H=96$,
following the main experimental protocol,
using three paired random seeds.
Beyond test MSE, we evaluate whether the learned
distribution reliably captures target--forecast relations
using two complementary metrics:

\begin{itemize}[nosep]
    \item \textbf{Regional Brier Score.}
    Measures how accurately the predicted probability mass
    reflects the target's actual geometric region.
    Let $\mathcal G=\{\mathrm{Near},\mathrm{Between},
    \mathrm{Below},\mathrm{Above}\}$.
    We compute
    \begin{equation}
    \mathrm{BS}_{\mathrm{reg}}
    =
    \frac{1}{N}
    \sum_{i=1}^{N}\sum_{r\in\mathcal G}
    \left(Q_i^{(r)}-\mathbb I[r_i^\star=r]\right)^2,
    \label{eq:regional_brier}
    \end{equation}
    where $Q_i^{(r)}$ is the predicted probability of
    region $r$ and $r_i^\star$ is the observed geometric label.
    Lower scores indicate more accurate regional probability
    assignments.

    \item \textbf{Beyond Expected Calibration Error (ECE).}
    Measures whether predicted Beyond probabilities agree
    with their observed frequencies.
    For each position $i$, let
    $p_i=Q_i^{(\mathrm{Below})}+Q_i^{(\mathrm{Above})}$
    and
    $b_i=\mathbb{I}[r_i^*\in\{\mathrm{Below},\mathrm{Above}\}]$.
    Partitioning predictions into $M=10$ equal-width
    probability bins $B_m$, we compute
    \begin{equation}
    \mathrm{ECE}_{\mathrm{Beyond}}
    =
    \sum_{m:\,|B_m|>0}
    \frac{|B_m|}{N}
    \left|\bar p_m-\bar b_m\right|,
    \label{eq:beyond_ece}
    \end{equation}
    where $\bar p_m$ and $\bar b_m$ denote the mean predicted
    probability and observed Beyond frequency in bin $B_m$,
    respectively, and $N$ is the number of evaluated positions.
    For example, among predictions assigning roughly $80\%$
    Beyond probability, approximately $80\%$ of targets
    should belong to Beyond.
    Lower ECE indicates better calibration.
\end{itemize}

\begin{figure*}[t]
    \centering
    \includegraphics[
        width=0.95\textwidth,
        height=0.22\textheight,
        keepaspectratio
    ]{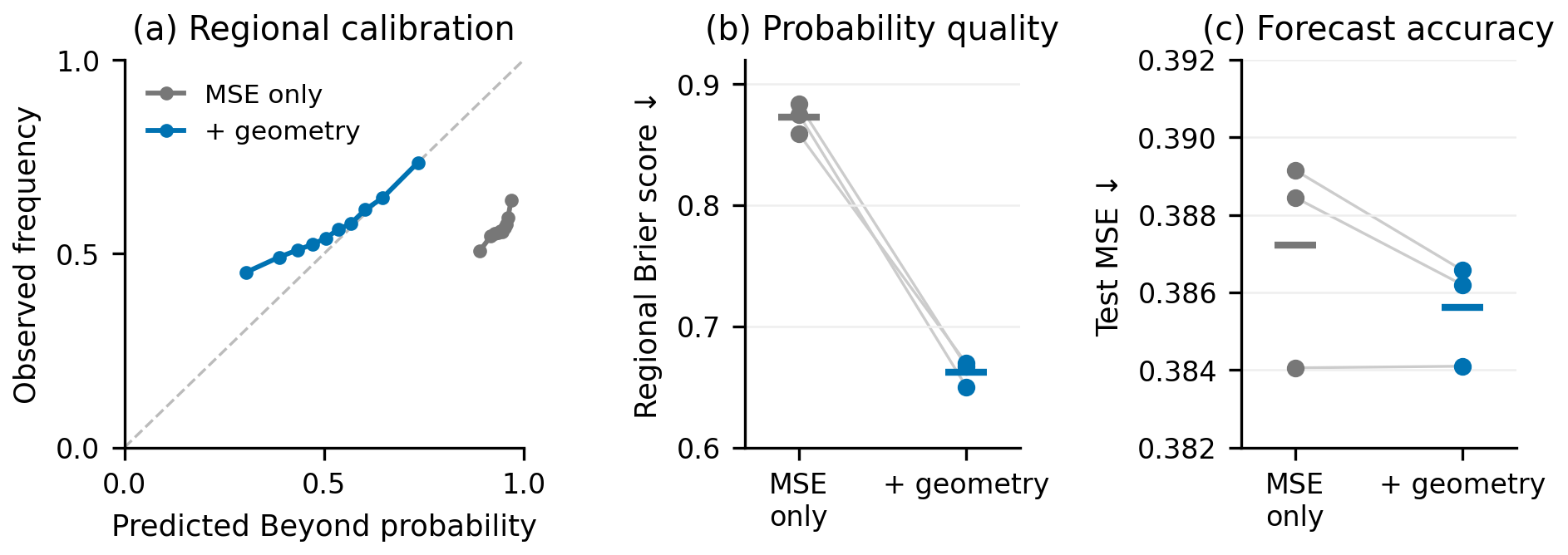}
    \caption{
    Effect of geometry supervision under fixed multi-view evidence.
    \textbf{(a)} Beyond calibration: predicted probabilities
    versus observed frequencies (dashed line: perfect calibration).
    \textbf{(b)} Regional Brier score, measuring the accuracy
    of geometric probability assignments.
    \textbf{(c)} Test MSE.
    In (b) and (c), dots represent paired random seeds,
    connecting lines indicate paired runs, and horizontal
    bars show averages; lower is better.
    }
    \label{fig:geometry_diagnosis}
\end{figure*}

\paragraph{Results and Analysis.}
Figure~\ref{fig:geometry_diagnosis} reveals how geometry supervision improves the learned distribution under identical multi-view evidence.
In Fig.~\ref{fig:geometry_diagnosis}(a), MSE-only training assigns $90$--$100\%$ Beyond probability to bins where only $50$--$65\%$ of targets actually lie Beyond, indicating substantial overconfidence.
Geometry supervision brings predicted probabilities closer to observed frequencies, reducing Beyond ECE from $0.375$ to $0.048$.
Across all four geometric regions, Fig.~\ref{fig:geometry_diagnosis}(b) shows a $24.1\%$ reduction in Regional Brier Score ($0.873$ to $0.662$), with consistent gains across three paired seeds.
Meanwhile, Fig.~\ref{fig:geometry_diagnosis}(c) shows that mean test MSE slightly improves from $0.3872$ to $0.3856$, improving in two seeds and remaining nearly unchanged in the third.

These findings reveal a fundamental distinction:
learning a distribution for point prediction does not necessarily yield meaningful target--forecast relational probabilities.
While MSE constrains the distribution's expectation, explicit geometry supervision aligns its regional probability mass with observed target--forecast relationships.
This highlights geometry supervision as a complementary learning objective beyond conventional distributional readouts, with potential relevance to broader probabilistic forecasting frameworks.

\subsection{Multi-View Benefits and Inference Efficiency}
\label{sec:accuracy_latency}

\begin{figure*}[t]
    \centering
    \includegraphics[width=0.24\linewidth]
    {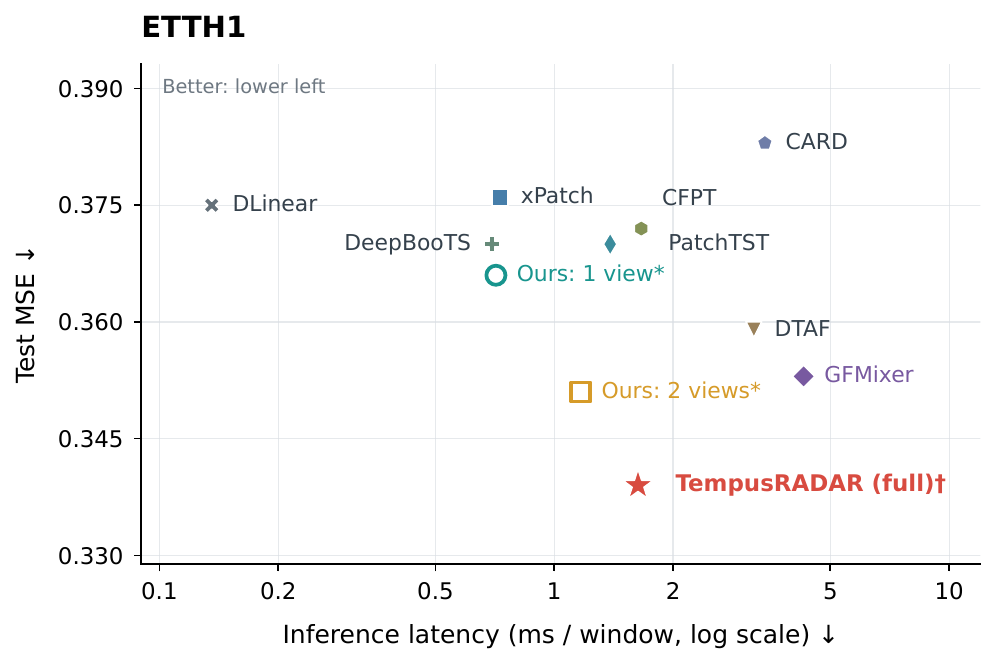}%
    \hfill
    \includegraphics[width=0.24\linewidth]
    {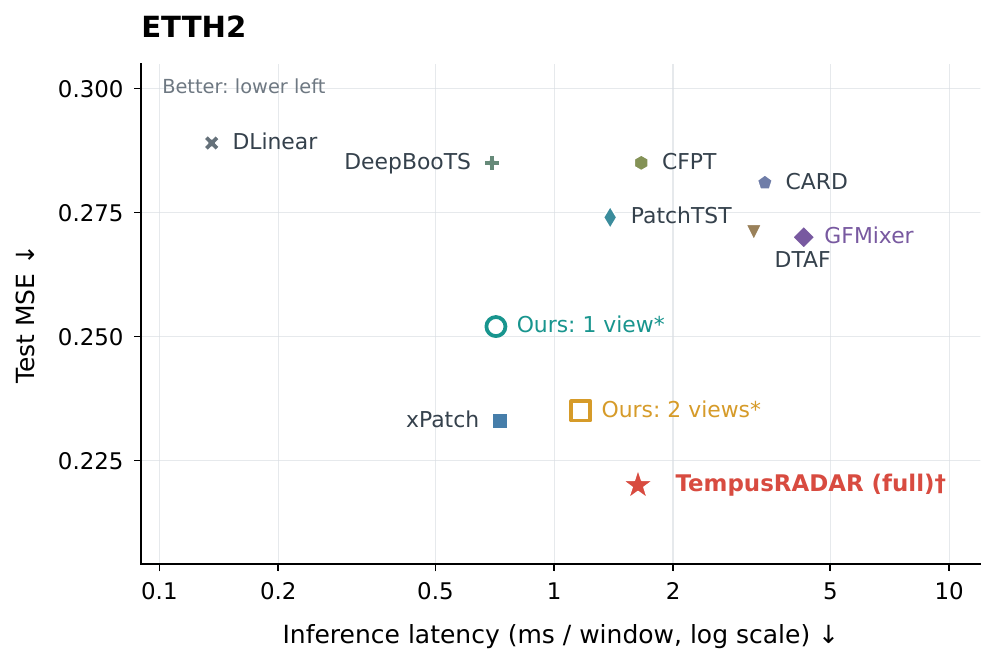}%
    \hfill
    \includegraphics[width=0.24\linewidth]
    {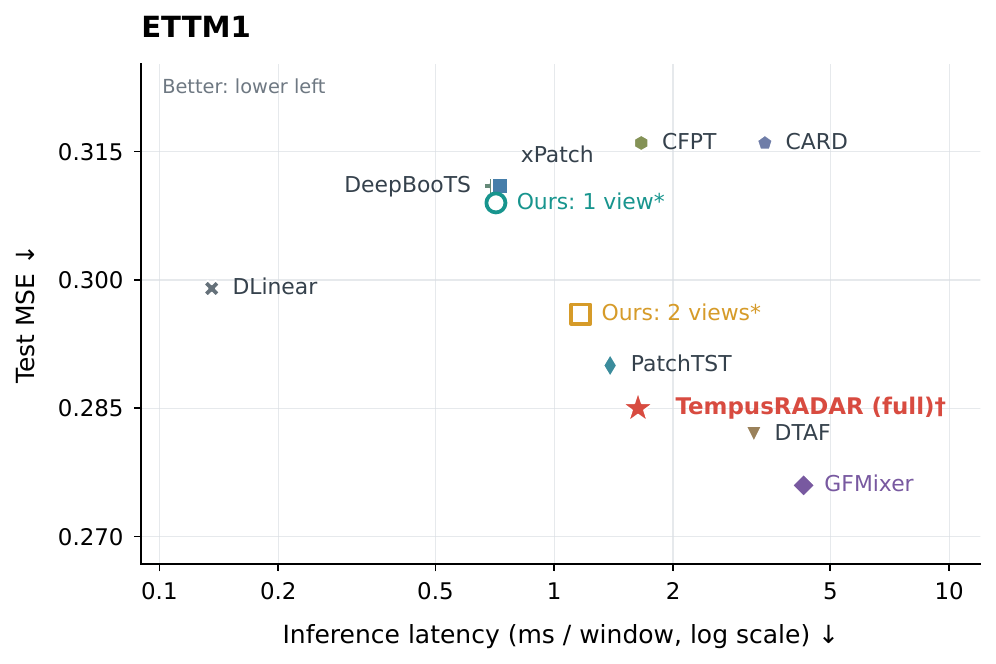}%
    \hfill
    \includegraphics[width=0.24\linewidth]
    {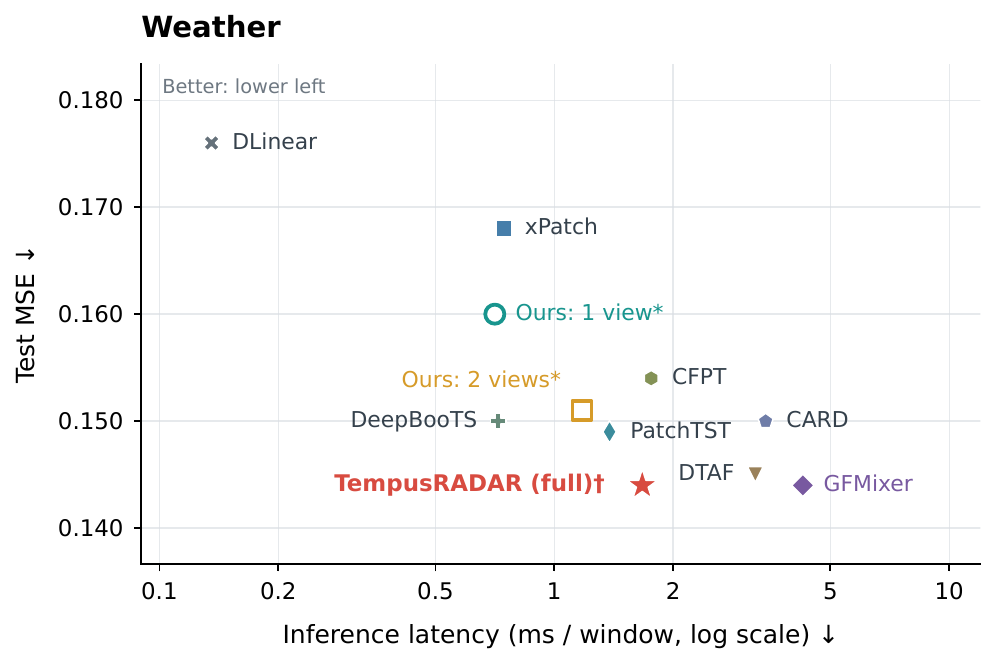}

    \caption{
    Forecasting accuracy versus inference latency on ETTh1, ETTh2, ETTm1, and Weather (left to right) at $H=96$.
    Each point represents a baseline or a TempusRADAR variant with one, two, or three structural views.
    The horizontal axis shows inference latency (log scale), and the vertical axis reports test MSE.
    Lower-left indicates better accuracy and efficiency.
    }
    \label{fig:accuracy_latency}
\end{figure*}

Using multiple structural views raises two practical questions: whether additional views improve forecasting accuracy and how much inference overhead they introduce.
We investigate both by comparing one-, two-, and three-view variants of TempusRADAR against representative forecasters on ETTh1, ETTh2, ETTm1, and Weather at $H=96$.
For the single-view variant, where no non-degenerate cross-view interval can be formed, we omit geometry supervision and retain the standard prediction objective.
Other forecasting settings follow the main experimental protocol.
Inference latency is independently profiled on an NVIDIA A100-PCIE-40GB GPU using GPU-resident inputs ($B=1$, $L=512$), FP32 computation, and disabled TF32.
We use seven variables for the ETT datasets and 21 for Weather.
After 40 warm-up calls, we report the median latency across nine blocks of 60 synchronized forward passes, including model-side preprocessing but excluding data loading and transfer.

Figure~\ref{fig:accuracy_latency} compares test MSE against inference latency, where the lower-left region indicates a more favorable accuracy--efficiency trade-off.
First, increasing the number of structural views consistently improves forecasting accuracy across all four datasets.
For example, on ETTh2, MSE decreases from approximately $0.252$ with one view to $0.235$ with two views and $0.220$ with the full three-view model.
Similar improvements on ETTm1 and Weather indicate that additional structural views provide useful complementary predictive evidence.
Second, these accuracy gains come with relatively modest inference overhead.
Despite using three views, TempusRADAR requires only $1.63$ ms per window on ETTh2, compared with $4.28$ ms for GFMixer, while achieving lower MSE.
On Weather, TempusRADAR matches GFMixer's MSE of $0.144$ with approximately $2.5\times$ faster inference.
On ETTm1, GFMixer achieves slightly lower MSE, but at substantially higher latency.

This efficiency is supported by TempusRADAR's lightweight design: parameter-free EMA, DWT, and FFT projections provide structural diversity, lightweight component-aware convolution and linear mappings encode the evidence, and a compact position-wise MLP performs distributional inference.
Moreover, geometry supervision introduces no additional optimization at inference time.
Together, these results show that exploiting multiple structural views can improve forecasting accuracy without requiring prohibitively expensive inference in TempusRADAR.

\section{Conclusion}

In this work, we show that multi-view predictive complementarity does not necessarily translate into better forecasts under predefined aggregation rules. Empirical diagnosis reveals the role of target–forecast geometry, while theoretical analysis provides further insight into these limitations. We propose TempusRADAR, which preserves heterogeneous structural evidence and reformulates aggregation as conditional target inference. Geometry-guided supervision explicitly shapes regional probability mass beyond what pointwise prediction loss alone can constrain. Extensive experiments across seven benchmarks demonstrate strong forecasting performance, while targeted ablations and controlled analyses validate the effectiveness of geometry-guided learning in improving regional probability estimates. These findings underscore the importance of target–forecast geometry in realizing multi-view predictive complementarity.

\bibliographystyle{ACM-Reference-Format}
\bibliography{references}

\appendix

\section{Theoretical Analysis}
\label{app:theory}

All results concern a fixed evidence encoder and the resulting
joint distribution of $(Y,\mathbf e,\mathbf u)$, where
$\mathbf u=T(\mathbf e)$ is measurable.
They apply to a scalar forecasting position and require no
independence across positions.
We assume $\mathbb E[Y^2+\|\mathbf u\|_2^2]<\infty$ throughout.
Risk is denoted by $R(f)=\mathbb E[(Y-f)^2]$;
all infima below range over measurable predictors of the
specified inputs.

\subsection{Proof of the Dual-Bottleneck Risk Decomposition}
\label{app:dual_bottleneck_proof}

\begin{proof}[Proof of Theorem~\ref{thm:dual_bottleneck}]
Every predictor with finite squared risk is square-integrable.
For such an $f(\mathbf u)$, conditional
expectation gives
\begin{equation}
\begin{aligned}
\mathbb E[(Y-f(\mathbf u))^2\mid\mathbf u]
={}&\operatorname{Var}(Y\mid\mathbf u)\\
&+(\mu_u-f(\mathbf u))^2.
\end{aligned}
\label{eq:app_conditional_risk}
\end{equation}
Let $R_u^*=\inf_f R(f(\mathbf u))$.
The conditional mean attains this infimum, so
$R_u^*=\mathbb E[\operatorname{Var}(Y\mid\mathbf u)]$.

A convex aggregate has the form
$f(\mathbf u)=\sum_m w_m(\mathbf u)u^{(m)}$, where
$w_m\geq0$ and $\sum_m w_m=1$.
For scalar forecasts, its attainable set is exactly
$\mathcal C(\mathbf u)=[u^-,u^+]$.
Hence its optimal output is
$\Pi_{\mathcal C(\mathbf u)}\mu_u$, and
\begin{equation}
R_{\mathrm{cvx}}^*=R_u^*+
\mathbb E\!\left[
\operatorname{dist}^2(\mu_u,\mathcal C(\mathbf u))
\right].
\label{eq:app_convex_risk}
\end{equation}
This projection is realized by interpolating between the
minimum and maximum forecasts, using a fixed index rule
to resolve ties. If $u^-=u^+$, the aggregate equals that
common value. The resulting weights are measurable.

Since $\sigma(\mathbf u)\subseteq\sigma(\mathbf e)$,
the tower property gives
$\mathbb E[\mu_e\mid\mathbf u]=\mu_u$.
The orthogonality of $Y-\mu_e$ to every square-integrable
function of $\mathbf e$ then yields
\begin{equation}
\begin{aligned}
R_u^*
&=\mathbb E[(Y-\mu_u)^2]\\
&=\mathbb E[(Y-\mu_e)^2]
+\mathbb E[(\mu_e-\mu_u)^2]\\
&=R_{\mathrm{ev}}^*+\Delta_{\mathrm{comp}}.
\end{aligned}
\label{eq:app_compression_identity}
\end{equation}
Combining Eqs.~\eqref{eq:app_convex_risk}
and~\eqref{eq:app_compression_identity} proves
Eq.~\eqref{eq:dual_bottleneck}.
Both terms are nonnegative.
The compression term vanishes exactly when $\mu_e=\mu_u$
almost surely. The geometric term vanishes exactly when
$\mu_u\in\mathcal C(\mathbf u)$ almost surely.\qedhere
\end{proof}

\paragraph{Scope of the comparison.}
The theorem compares forecast-only convex aggregation with
prediction from the complete evidence.
If convex weights also observe $\mathbf e$, the same
conditional-risk argument instead gives
\begin{equation}
R_{\mathrm{cvx},e}^*-R_{\mathrm{ev}}^*
=\mathbb E\!\left[
\operatorname{dist}^2(\mu_e,\mathcal C(\mathbf u))\right].
\label{eq:app_same_evidence_geometry}
\end{equation}
This separates the output restriction from input compression
when the aggregation heads receive identical evidence.
Neither comparison asserts that all existing aggregation
architectures belong to the forecast-only convex class.

\subsection{Expressiveness of Distributional Readout}
\label{app:distributional_expressiveness}

\begin{proposition}[Support-induced prediction space]
\label{prop:support_readout}
Let $\mathcal Z=\{z_1<\cdots<z_K\}\subset\mathbb R$,
$K\geq2$, be a fixed finite support, and let
$\Delta^{K-1}=\{\mathbf q\in\mathbb R_{\geq0}^K:
\sum_kq_k=1\}$.
Write $m_q(\mathbf e)=\sum_kq_k(\mathbf e)z_k$ for the readout.
Then
\begin{equation}
\left\{\sum_k q_kz_k:\mathbf q\in\Delta^{K-1}\right\}
=[z_1,z_K].
\label{eq:app_support_range}
\end{equation}
Consequently, the infimum risk $R_{\mathcal Z}^*$ over
all measurable evidence-conditioned distributions on
$\mathcal Z$ is
\begin{equation}
R_{\mathcal Z}^*=R_{\mathrm{ev}}^*+
\underbrace{\mathbb E\!\left[
\operatorname{dist}^2(\mu_e,[z_1,z_K])\right]}
_{\Delta_{\mathrm{supp}}}.
\label{eq:app_support_risk}
\end{equation}
\end{proposition}

\begin{proof}
Every expectation is a convex combination of the support
values, and therefore belongs to $[z_1,z_K]$.
Conversely, for any $a\in[z_1,z_K]$, choose
\begin{equation}
q_1=\frac{z_K-a}{z_K-z_1},
\qquad
q_K=\frac{a-z_1}{z_K-z_1},
\label{eq:app_endpoint_interpolation}
\end{equation}
with all other entries zero.
The resulting expectation equals $a$.
Conditioning on $\mathbf e$ decomposes squared risk into
$\operatorname{Var}(Y\mid\mathbf e)+(\mu_e-m_q)^2$.
The optimal admissible mean is thus
$\Pi_{[z_1,z_K]}\mu_e$.
It is measurable and is realized by the endpoint weights
in Eq.~\eqref{eq:app_endpoint_interpolation}.
Taking expectations proves Eq.~\eqref{eq:app_support_risk}.\qedhere
\end{proof}

Combining Proposition~\ref{prop:support_readout} with
Theorem~\ref{thm:dual_bottleneck} gives
\begin{equation}
R_{\mathrm{cvx}}^*-R_{\mathcal Z}^*
=\Delta_{\mathrm{comp}}+\Delta_{\mathrm{geom}}
-\Delta_{\mathrm{supp}}.
\label{eq:app_risk_comparison}
\end{equation}
If $\mu_e\in[z_1,z_K]$ almost surely, the support penalty
vanishes. Thus, support coverage determines whether the
ideal distributional readout can realize the full risk
reduction characterized by the two bottlenecks.
Finite support does not force the mean onto a grid node;
its range is the entire interval in
Eq.~\eqref{eq:app_support_range}.

These statements concern all measurable probability maps,
not the capacity or optimization of a particular neural head.
For finite softmax logits, distributions with zero entries
are approached in the limit: the strictly positive vector
$(1-\delta)\mathbf q+\delta\mathbf1/K$ converges to
$\mathbf q$ as $\delta\downarrow0$.
It has measurable logits given by its componentwise logarithm.
Since the support is bounded, the corresponding squared
risks converge as well. The same risk infimum therefore
holds over all measurable softmax logits.

\subsection{Consistency of Geometry-Guided Supervision}
\label{app:geometry_scoring_proof}

For the fixed encoder, let $\mathcal R_{\mathbf u}$ be
the method's measurable partition into
$\mathcal G=\{\mathrm{Near},\mathrm{Between},
\mathrm{Below},\mathrm{Above}\}$.
Define $G=\mathcal R_{\mathbf u}(Y)$,
$p_r(\mathbf e)=\Pr(G=r\mid\mathbf e)$, and
$Q_r(\mathbf e)=\sum_{k:\mathcal R_{\mathbf u}(z_k)=r}
q_k(\mathbf e)$.
Empty sums equal zero.
We use the conventions $0\log0=0$, $0\log(0/a)=0$ for $a\geq0$,
and $p\log(p/0)=+\infty$ for $p>0$.

\begin{proposition}[Regional propriety and joint consistency]
\label{prop:geometry_consistency}
For any measurable probability map $q$,
\begin{equation}
\begin{aligned}
\mathbb E[-\log Q_G(\mathbf e)\mid\mathbf e]
={}&H(p(\mathbf e))\\
&+D_{\mathrm{KL}}(p(\mathbf e)\Vert Q(\mathbf e)).
\end{aligned}
\label{eq:app_geometry_proper}
\end{equation}
With squared prediction loss and
$\lambda_{\mathrm{geo}}>0$, define
$J(q)=\mathbb E[(Y-m_q(\mathbf e))^2
-\lambda_{\mathrm{geo}}\log Q_G(\mathbf e)]$.
Then
\begin{equation}
\begin{aligned}
J(q)
={}&R_{\mathrm{ev}}^*
+\lambda_{\mathrm{geo}}H(G\mid\mathbf e)\\
&+\mathbb E[(m_q(\mathbf e)-\mu_e)^2]\\
&+\lambda_{\mathrm{geo}}\mathbb E\!\left[
D_{\mathrm{KL}}(p(\mathbf e)\Vert Q(\mathbf e))\right].
\end{aligned}
\label{eq:app_joint_risk}
\end{equation}
If the predictor class contains a measurable
$q^\dagger$ satisfying
\begin{equation}
m_{q^\dagger}(\mathbf e)=\mu_e,
\qquad Q_{q^\dagger}(\mathbf e)=p(\mathbf e)
\quad\text{a.s.},
\label{eq:app_joint_realizability}
\end{equation}
then its minimum population objective is
$R_{\mathrm{ev}}^*+
\lambda_{\mathrm{geo}}H(G\mid\mathbf e)$.
Every minimizer recovers both the conditional mean and
the conditional region probabilities almost surely.
\end{proposition}

\begin{proof}
Conditionally on $\mathbf e$, the label $G$ has categorical
probabilities $p(\mathbf e)$. Therefore
\begin{equation}
\begin{aligned}
-\sum_r p_r\log Q_r
&=-\sum_r p_r\log p_r
+\sum_r p_r\log\frac{p_r}{Q_r}\\
&=H(p)+D_{\mathrm{KL}}(p\Vert Q),
\end{aligned}
\label{eq:app_ce_identity}
\end{equation}
where the identity also holds with value $+\infty$.
Taking expectations and adding
\begin{equation}
\mathbb E[(Y-m_q)^2]
=R_{\mathrm{ev}}^*+\mathbb E[(m_q-\mu_e)^2]
\label{eq:app_mean_risk}
\end{equation}
proves Eq.~\eqref{eq:app_joint_risk},
which is the identity stated in Eq.~\eqref{eq:theory_joint_risk}.
Both excess terms are nonnegative, and
Eq.~\eqref{eq:app_joint_realizability} makes both zero.
At any minimizer, their expectations must therefore vanish,
which implies $m_q=\mu_e$ and $Q=p$ almost surely.
For the regional loss alone, $Q=p$ is likewise its unique
optimal regional probability vector whenever attainable.\qedhere
\end{proof}

\paragraph{Joint attainability on finite support.}
The requirement in Eq.~\eqref{eq:app_joint_realizability}
depends on both regional coverage and the support values.
For a given evidence realization, define
$\mathcal Z_r(\mathbf e)=
\{z_k:\mathcal R_{\mathbf u}(z_k)=r\}$ and
$\mathcal A(\mathbf e)=\{r:p_r(\mathbf e)>0\}$.
For each $r\in\mathcal A$, a necessary condition is
$\mathcal Z_r\neq\varnothing$; otherwise the geometry loss
is infinite on that realization.
When this condition holds, write
$a_r=\min\mathcal Z_r$ and $b_r=\max\mathcal Z_r$.
A probability vector simultaneously realizing the two
targets exists if and only if
\begin{equation}
\mu_e\in
\left[\sum_{r\in\mathcal A}p_ra_r,
      \sum_{r\in\mathcal A}p_rb_r\right].
\label{eq:app_joint_support_condition}
\end{equation}
Indeed, fixing regional masses at $p_r$ makes each
within-region mean range over $[a_r,b_r]$.
The set of possible overall means is exactly the weighted
sum of these intervals, giving
Eq.~\eqref{eq:app_joint_support_condition}.
Endpoint mixing realizes every mean in this interval;
with finite support, the construction can be chosen
measurably. These pointwise conditions therefore
characterize joint attainability over all measurable
probability maps when they hold almost surely.

For softmax parameterizations, boundary solutions are
understood in the closure of the probability class.
Smoothing a jointly realizing $q^\dagger$ as above makes
the mean error tend to zero, while its regional KL error
is bounded by $-\log(1-\delta)$.
Thus the same optimal value is an infimum over all
measurable finite logits; a fixed neural architecture
may still have approximation error.

\paragraph{Unsupported geometric regions.}
If $\mathcal Z_G(\mathbf e)=\varnothing$ on an event of positive
probability, then $Q_G(\mathbf e)=0$ there and the unmasked
geometric logarithmic loss is infinite. Thus, finite unmasked
risk requires support coverage for the realized labels.
If an implementation instead excludes unsupported labels,
the target of the masked objective changes. In particular,
let $\mathcal S(\mathbf e)=\{r:\mathcal Z_r(\mathbf e)\ne\varnothing\}$,
$a(\mathbf e)=\Pr(G\in\mathcal S(\mathbf e)\mid\mathbf e)$,
and, when $a(\mathbf e)>0$, let
$p_r^{\mathcal S}(\mathbf e)=p_r(\mathbf e)/a(\mathbf e)$
for $r\in\mathcal S(\mathbf e)$. Then
\begin{equation}
\begin{aligned}
&\mathbb E[-\mathbf1_{\{G\in\mathcal S(\mathbf e)\}}\log Q_G
\mid\mathbf e]\\
&\quad=a(\mathbf e)\left[H(p^{\mathcal S}(\mathbf e))
+D_{\mathrm{KL}}(p^{\mathcal S}(\mathbf e)\Vert Q(\mathbf e))\right].
\end{aligned}
\label{eq:app_masked_geometry_risk}
\end{equation}
Here $Q$ assigns probability only to regions in $\mathcal S$.
For $a(\mathbf e)=0$, the masked conditional loss is zero.
Hence, masking targets conditional regional probabilities
among supported labels, not the original $p$.
The unmasked consistency result above should not be
applied unchanged to a masked implementation.

\paragraph{Interpretation.}

The consistency result is a population statement for
fixed evidence and geometric references, not a
convergence guarantee for end-to-end training.
It supports the distinct roles of the two objectives
without asserting that geometric supervision must
improve finite-sample MSE over unrestricted regression.

\section{Full results of long-term forecasting} \label{app:full-result}

\paragraph{Full results.}
Table~\ref{tab:mainResults} presents the complete MSE and MAE results across seven benchmarks and four prediction horizons.

\begin{table*}[htbp]
\centering
\caption{Multivariate long-term forecasting full results with different prediction lengths $H \in \{96,192,336,720\}$. Best results are in \textbf{bold} and second-best results are \underline{underlined}.}
\label{tab:mainResults}
\resizebox{\textwidth}{!}{
\begin{tabular}{l|c|cc|cc|cc|cc|cc|cc|cc|cc|cc|cc|cc}
\toprule
& & \multicolumn{2}{c|}{\textbf{Ours}}
& \multicolumn{12}{c|}{\textbf{Multi-branch Modeling}}
& \multicolumn{8}{c}{\textbf{Multiscale Modeling and General Forecasting Baselines}} \\
\cmidrule(lr){3-4}\cmidrule(lr){5-16}\cmidrule(lr){17-24}
\textbf{Dataset} & \textbf{Horizon}
& \multicolumn{2}{c|}{\textbf{TempusRADAR (Ours)}}
& \multicolumn{2}{c|}{\textbf{GFMixer (2026)}}
& \multicolumn{2}{c|}{\textbf{DeepBooTS (2026)}}
& \multicolumn{2}{c|}{\textbf{DTAF (2026)}}
& \multicolumn{2}{c|}{\textbf{CFPT (2025)}}
& \multicolumn{2}{c|}{\textbf{xPatch (2025)}}
& \multicolumn{2}{c|}{\textbf{ATFNet (2024)}}
& \multicolumn{2}{c|}{\textbf{TimeMixer++ (2025)}}
& \multicolumn{2}{c|}{\textbf{CARD (2024)}}
& \multicolumn{2}{c|}{\textbf{DLinear (2023)}}
& \multicolumn{2}{c}{\textbf{PatchTST (2023)}} \\
\textbf{Metric} &
& MSE & MAE & MSE & MAE & MSE & MAE
& MSE & MAE & MSE & MAE & MSE & MAE
& MSE & MAE & MSE & MAE & MSE & MAE
& MSE & MAE & MSE & MAE \\
\midrule
\multirow{5}{*}{\textbf{ETTh1}} & 96 & \textbf{0.339} & \textbf{0.380} & \underline{0.353} & 0.390 & 0.370 & 0.394 & 0.359 & \underline{0.384} & 0.372 & 0.391 & 0.376 & 0.386 & 0.413 & 0.441 & 0.361 & 0.403 & 0.383 & 0.391 & 0.375 & 0.399 & 0.370 & 0.399 \\
 & 192 & \textbf{0.358} & \textbf{0.391} & \underline{0.391} & 0.412 & 0.423 & 0.427 & 0.400 & 0.414 & 0.425 & 0.421 & 0.417 & \underline{0.407} & 0.468 & 0.483 & 0.416 & 0.441 & 0.435 & 0.420 & 0.405 & 0.416 & 0.413 & 0.416 \\
 & 336 & \textbf{0.391} & \textbf{0.412} & \underline{0.402} & \underline{0.421} & 0.465 & 0.446 & 0.415 & 0.424 & 0.467 & 0.442 & 0.449 & 0.425 & 0.551 & 0.536 & 0.430 & 0.434 & 0.479 & 0.442 & 0.439 & 0.443 & 0.422 & 0.436 \\
 & 720 & \textbf{0.412} & 0.469 & 0.446 & 0.463 & 0.465 & 0.464 & \underline{0.421} & \textbf{0.449} & 0.466 & 0.461 & 0.470 & 0.456 & 0.666 & 0.604 & 0.467 & \underline{0.451} & 0.471 & 0.461 & 0.472 & 0.490 & 0.447 & 0.466 \\
 & Avg & \textbf{0.375} & \textbf{0.413} & \underline{0.398} & 0.422 & 0.431 & 0.433 & 0.399 & \underline{0.418} & 0.433 & 0.429 & 0.428 & 0.419 & 0.525 & 0.516 & 0.419 & 0.432 & 0.442 & 0.429 & 0.423 & 0.437 & 0.413 & 0.429 \\
\midrule
\multirow{5}{*}{\textbf{ETTh2}} & 96 & \textbf{0.220} & \underline{0.301} & 0.270 & 0.332 & 0.285 & 0.333 & 0.271 & 0.329 & 0.285 & 0.336 & \underline{0.233} & \textbf{0.300} & 0.295 & 0.344 & 0.276 & 0.328 & 0.281 & 0.330 & 0.289 & 0.353 & 0.274 & 0.336 \\
 & 192 & \textbf{0.265} & \textbf{0.335} & 0.332 & 0.374 & 0.354 & 0.377 & 0.330 & 0.367 & 0.363 & 0.388 & \underline{0.291} & \underline{0.338} & 0.390 & 0.408 & 0.342 & 0.379 & 0.363 & 0.381 & 0.383 & 0.418 & 0.339 & 0.379 \\
 & 336 & \textbf{0.305} & \textbf{0.369} & \underline{0.324} & 0.380 & 0.405 & 0.420 & 0.364 & 0.395 & 0.413 & 0.426 & 0.344 & \underline{0.377} & 0.465 & 0.464 & 0.346 & 0.398 & 0.411 & 0.418 & 0.448 & 0.465 & 0.329 & 0.380 \\
 & 720 & 0.383 & 0.427 & \textbf{0.374} & 0.425 & 0.418 & 0.438 & 0.392 & 0.424 & 0.396 & \underline{0.422} & 0.407 & 0.427 & 0.515 & 0.513 & 0.392 & \textbf{0.415} & 0.416 & 0.431 & 0.605 & 0.551 & \underline{0.379} & \underline{0.422} \\
 & Avg & \textbf{0.293} & \textbf{0.358} & 0.325 & 0.378 & 0.366 & 0.392 & 0.339 & 0.379 & 0.364 & 0.393 & \underline{0.319} & \underline{0.361} & 0.416 & 0.432 & 0.339 & 0.380 & 0.368 & 0.390 & 0.431 & 0.447 & 0.330 & 0.379 \\
\midrule
\multirow{5}{*}{\textbf{ETTm1}} & 96 & 0.285 & 0.344 & \textbf{0.276} & 0.338 & 0.311 & 0.340 & \underline{0.282} & \textbf{0.330} & 0.316 & 0.356 & 0.311 & 0.346 & 0.339 & 0.375 & 0.310 & \underline{0.334} & 0.316 & 0.347 & 0.299 & 0.343 & 0.290 & 0.342 \\
 & 192 & \textbf{0.312} & 0.362 & \underline{0.314} & \underline{0.361} & 0.363 & 0.379 & 0.325 & \textbf{0.358} & 0.354 & 0.380 & 0.348 & 0.368 & 0.367 & 0.388 & 0.348 & 0.362 & 0.363 & 0.370 & 0.335 & 0.365 & 0.332 & 0.369 \\
 & 336 & \underline{0.346} & 0.381 & \textbf{0.343} & \underline{0.380} & 0.393 & 0.391 & 0.357 & \textbf{0.376} & 0.383 & 0.400 & 0.388 & 0.391 & 0.392 & 0.406 & 0.376 & 0.391 & 0.392 & 0.390 & 0.369 & 0.386 & 0.366 & 0.392 \\
 & 720 & 0.410 & 0.414 & \textbf{0.402} & \underline{0.409} & 0.454 & 0.442 & \underline{0.407} & \textbf{0.407} & 0.444 & 0.434 & 0.461 & 0.430 & 0.453 & 0.444 & 0.440 & 0.423 & 0.458 & 0.425 & 0.425 & 0.421 & 0.416 & 0.420 \\
 & Avg & \underline{0.338} & 0.375 & \textbf{0.334} & \underline{0.372} & 0.380 & 0.388 & 0.343 & \textbf{0.368} & 0.374 & 0.393 & 0.377 & 0.384 & 0.388 & 0.403 & 0.369 & 0.378 & 0.382 & 0.383 & 0.357 & 0.379 & 0.351 & 0.381 \\
\midrule
\multirow{5}{*}{\textbf{ETTm2}} & 96 & \textbf{0.154} & 0.247 & \underline{0.161} & 0.252 & 0.171 & 0.250 & \underline{0.161} & \underline{0.246} & 0.167 & 0.249 & 0.164 & 0.248 & 0.178 & 0.266 & 0.170 & \textbf{0.245} & 0.169 & 0.248 & 0.167 & 0.269 & 0.166 & 0.255 \\
 & 192 & \textbf{0.210} & \underline{0.286} & 0.217 & 0.293 & 0.235 & 0.292 & \underline{0.215} & \textbf{0.284} & 0.232 & 0.292 & 0.230 & 0.291 & 0.260 & 0.324 & 0.229 & 0.291 & 0.234 & 0.292 & 0.224 & 0.303 & 0.223 & 0.296 \\
 & 336 & \textbf{0.265} & \underline{0.322} & \underline{0.267} & 0.328 & 0.293 & 0.330 & 0.269 & \textbf{0.318} & 0.290 & 0.331 & 0.292 & 0.331 & 0.328 & 0.363 & 0.303 & 0.343 & 0.294 & 0.339 & 0.281 & 0.342 & 0.274 & 0.329 \\
 & 720 & \textbf{0.322} & \textbf{0.370} & \underline{0.346} & \underline{0.375} & 0.393 & 0.389 & 0.367 & 0.384 & 0.385 & 0.389 & 0.381 & 0.383 & 0.448 & 0.435 & 0.373 & 0.399 & 0.390 & 0.388 & 0.397 & 0.421 & 0.362 & 0.385 \\
 & Avg & \textbf{0.238} & \textbf{0.306} & \underline{0.248} & 0.312 & 0.273 & 0.315 & 0.253 & \underline{0.308} & 0.269 & 0.315 & 0.267 & 0.313 & 0.304 & 0.347 & 0.269 & 0.320 & 0.272 & 0.317 & 0.267 & 0.334 & 0.256 & 0.316 \\
\midrule
\multirow{5}{*}{\textbf{weather}} & 96 & \textbf{0.144} & 0.193 & \textbf{0.144} & 0.194 & 0.150 & 0.201 & \underline{0.145} & \textbf{0.185} & 0.154 & 0.200 & 0.168 & 0.203 & 0.173 & 0.221 & 0.155 & 0.205 & 0.150 & \underline{0.188} & 0.176 & 0.237 & 0.149 & 0.198 \\
 & 192 & \textbf{0.189} & \underline{0.237} & \textbf{0.189} & 0.238 & 0.194 & 0.244 & \underline{0.190} & \textbf{0.228} & 0.203 & 0.242 & 0.214 & 0.245 & 0.214 & 0.259 & 0.201 & 0.245 & 0.202 & 0.238 & 0.220 & 0.282 & 0.194 & 0.241 \\
 & 336 & 0.239 & 0.277 & 0.242 & 0.279 & 0.245 & 0.282 & 0.241 & \underline{0.269} & 0.261 & 0.286 & \textbf{0.236} & 0.273 & 0.264 & 0.297 & \underline{0.237} & \textbf{0.265} & 0.260 & 0.282 & 0.265 & 0.319 & 0.245 & 0.282 \\
 & 720 & \textbf{0.307} & \underline{0.328} & \textbf{0.307} & \underline{0.328} & 0.320 & 0.336 & 0.313 & \textbf{0.321} & 0.340 & 0.339 & \underline{0.309} & \textbf{0.321} & 0.332 & 0.343 & 0.312 & 0.334 & 0.343 & 0.353 & 0.333 & 0.362 & 0.314 & 0.334 \\
 & Avg & \textbf{0.220} & \underline{0.259} & \underline{0.221} & 0.260 & 0.227 & 0.266 & 0.222 & \textbf{0.251} & 0.240 & 0.267 & 0.232 & 0.261 & 0.246 & 0.280 & 0.226 & 0.262 & 0.239 & 0.265 & 0.249 & 0.300 & 0.226 & 0.264 \\
\midrule
\multirow{5}{*}{\textbf{Electricity}} & 96 & \textbf{0.127} & 0.223 & 0.130 & 0.227 & \underline{0.128} & 0.223 & 0.129 & \textbf{0.221} & 0.136 & 0.231 & 0.159 & 0.244 & 0.131 & 0.227 & 0.135 & \underline{0.222} & 0.141 & 0.233 & 0.197 & 0.282 & 0.190 & 0.296 \\
 & 192 & \textbf{0.144} & \underline{0.240} & \textbf{0.144} & 0.241 & 0.148 & \underline{0.240} & \underline{0.146} & \textbf{0.235} & 0.153 & 0.246 & 0.160 & 0.248 & 0.148 & 0.244 & 0.147 & \textbf{0.235} & 0.160 & 0.250 & 0.196 & 0.285 & 0.199 & 0.304 \\
 & 336 & \textbf{0.159} & 0.256 & \underline{0.161} & 0.259 & 0.164 & 0.260 & 0.165 & \underline{0.254} & 0.168 & 0.265 & 0.182 & 0.267 & 0.164 & 0.262 & 0.164 & \textbf{0.245} & 0.173 & 0.263 & 0.209 & 0.301 & 0.217 & 0.319 \\
 & 720 & \textbf{0.190} & 0.285 & 0.193 & 0.289 & \underline{0.192} & \underline{0.284} & 0.200 & \textbf{0.283} & 0.199 & 0.293 & 0.216 & 0.298 & 0.200 & 0.295 & 0.212 & 0.310 & 0.197 & \underline{0.284} & 0.245 & 0.333 & 0.258 & 0.352 \\
 & Avg & \textbf{0.155} & \underline{0.251} & \underline{0.157} & 0.254 & 0.158 & 0.252 & 0.160 & \textbf{0.248} & 0.164 & 0.259 & 0.179 & 0.264 & 0.161 & 0.257 & 0.165 & 0.253 & 0.168 & 0.258 & 0.212 & 0.300 & 0.216 & 0.318 \\
\midrule
\multirow{5}{*}{\textbf{Traffic}} & 96 & 0.362 & \underline{0.235} & \underline{0.353} & 0.242 & \textbf{0.350} & 0.250 & 0.370 & \textbf{0.232} & 0.444 & 0.274 & 0.471 & 0.275 & 0.376 & 0.264 & 0.392 & 0.253 & 0.419 & 0.269 & 0.410 & 0.282 & 0.360 & 0.249 \\
 & 192 & \underline{0.375} & \textbf{0.242} & \textbf{0.364} & 0.249 & \underline{0.375} & 0.261 & 0.392 & \underline{0.243} & 0.460 & 0.280 & 0.478 & 0.272 & 0.394 & 0.273 & 0.402 & 0.258 & 0.443 & 0.276 & 0.423 & 0.287 & \underline{0.375} & 0.256 \\
 & 336 & 0.391 & \textbf{0.250} & \textbf{0.377} & 0.257 & \underline{0.381} & 0.264 & 0.408 & \underline{0.252} & 0.477 & 0.289 & 0.501 & 0.276 & 0.406 & 0.278 & 0.428 & 0.263 & 0.460 & 0.283 & 0.436 & 0.296 & 0.392 & 0.264 \\
 & 720 & 0.425 & 0.275 & \underline{0.421} & 0.281 & \textbf{0.386} & \textbf{0.268} & 0.441 & \underline{0.269} & 0.499 & 0.313 & 0.547 & 0.291 & 0.437 & 0.299 & 0.441 & 0.282 & 0.490 & 0.299 & 0.466 & 0.315 & 0.432 & 0.286 \\
 & Avg & 0.388 & \underline{0.251} & \underline{0.379} & 0.257 & \textbf{0.373} & 0.261 & 0.403 & \textbf{0.249} & 0.470 & 0.289 & 0.499 & 0.279 & 0.403 & 0.279 & 0.416 & 0.264 & 0.453 & 0.282 & 0.434 & 0.295 & 0.390 & 0.264 \\
\bottomrule
\end{tabular}
}
\end{table*}

\paragraph{Training Stability.}
Following established practices in long-term time series forecasting, we independently train TempusRADAR from scratch with five random seeds to assess training stability.
Table~\ref{tab:training_stability} reports the mean and standard deviation of test MSE and MAE across all seven datasets and four prediction horizons.

\begin{table*}[t]
\centering
\caption{
Training stability of TempusRADAR across five independent
runs. Results are reported as mean $\pm$ standard deviation
for MSE and MAE over four prediction horizons.
}
\label{tab:training_stability}
\small
\setlength{\tabcolsep}{5pt}
\renewcommand{\arraystretch}{1.12}

\resizebox{\textwidth}{!}{%
\begin{tabular}{@{}c*{8}{c}@{}}
\toprule
& \multicolumn{2}{c}{\textbf{ETTh1}}
& \multicolumn{2}{c}{\textbf{ETTh2}}
& \multicolumn{2}{c}{\textbf{ETTm1}}
& \multicolumn{2}{c}{\textbf{ETTm2}} \\
\cmidrule(lr){2-3}
\cmidrule(lr){4-5}
\cmidrule(lr){6-7}
\cmidrule(lr){8-9}
$H$ & MSE & MAE & MSE & MAE
    & MSE & MAE & MSE & MAE \\
\midrule
96
& $0.339\pm0.002$ & $0.380\pm0.002$
& $0.220\pm0.001$ & $0.301\pm0.002$
& $0.285\pm0.002$ & $0.344\pm0.001$
& $0.154\pm0.001$ & $0.247\pm0.001$ \\
192
& $0.358\pm0.003$ & $0.391\pm0.002$
& $0.265\pm0.002$ & $0.335\pm0.002$
& $0.312\pm0.002$ & $0.362\pm0.003$
& $0.210\pm0.003$ & $0.286\pm0.002$ \\
336
& $0.391\pm0.003$ & $0.412\pm0.001$
& $0.305\pm0.003$ & $0.369\pm0.003$
& $0.346\pm0.003$ & $0.381\pm0.002$
& $0.265\pm0.002$ & $0.322\pm0.003$ \\
720
& $0.412\pm0.004$ & $0.469\pm0.002$
& $0.383\pm0.004$ & $0.427\pm0.003$
& $0.410\pm0.003$ & $0.414\pm0.002$
& $0.322\pm0.005$ & $0.370\pm0.003$ \\
\bottomrule
\end{tabular}%
}

\vspace{7pt}

\resizebox{0.76\textwidth}{!}{%
\begin{tabular}{@{}c*{6}{c}@{}}
\toprule
& \multicolumn{2}{c}{\textbf{Weather}}
& \multicolumn{2}{c}{\textbf{Electricity}}
& \multicolumn{2}{c}{\textbf{Traffic}} \\
\cmidrule(lr){2-3}
\cmidrule(lr){4-5}
\cmidrule(lr){6-7}
$H$ & MSE & MAE & MSE & MAE & MSE & MAE \\
\midrule
96
& $0.144\pm0.002$ & $0.193\pm0.001$
& $0.127\pm0.001$ & $0.223\pm0.001$
& $0.362\pm0.003$ & $0.235\pm0.004$ \\
192
& $0.189\pm0.002$ & $0.237\pm0.001$
& $0.144\pm0.001$ & $0.240\pm0.002$
& $0.375\pm0.003$ & $0.242\pm0.003$ \\
336
& $0.239\pm0.002$ & $0.277\pm0.002$
& $0.159\pm0.002$ & $0.256\pm0.001$
& $0.391\pm0.004$ & $0.250\pm0.005$ \\
720
& $0.307\pm0.003$ & $0.328\pm0.004$
& $0.190\pm0.002$ & $0.285\pm0.003$
& $0.425\pm0.004$ & $0.275\pm0.006$ \\
\bottomrule
\end{tabular}%
}
\end{table*}

\section{Ablation Implementation}
\label{app:ablation_details}

\paragraph{Shared setup.}
All variants retain the EMA, DWT, and FFT projections in
Eq.~\eqref{eq:multi_view_projection} and are retrained under the same
data splits, forecasting horizons, and optimization protocols as the
full model.
Table~\ref{tab:ablation} averages MSE and MAE over
$H\in\{96,192,336,720\}$.
We use $\mathbf e_{h,c}\in\mathbb R^{2|\mathcal V|}$ for the
position-aligned evidence in Eq.~\eqref{eq:evidence_stack}, and
$U_{h,c}^{(m)}=E_{M,h,c}^{(m)}+E_{D,h,c}^{(m)}$ for each view's
composite forecast.
Unless explicitly replaced below, the remaining components and
objectives follow the full model.
For variants retaining geometry supervision, the geometric regions and
labels are defined using each variant's own composite forecasts, as in
Eqs.~\eqref{eq:spatial_relation}--\eqref{eq:geometry_label}.

\subsection{Complementarity-Preserving Evidence Encoding}

\paragraph{w/o Dynamic-Prioritized Gating.}
We replace the learnable gate in Eq.~\eqref{eq:dynamic_gating} with
$\rho\equiv1$, so that
$\widetilde{\mathbf M}^{(m)}=\mathbf M^{(m)}$ throughout training and
inference.
The macro convolutional encoder and dynamic linear encoder in
Eq.~\eqref{eq:component_encoding} are retained.
This intervention removes macro attenuation while preserving both
components, their dedicated temporal mappings, and the full
geometry-guided objective in Eq.~\eqref{eq:joint_loss}.

\paragraph{w/ Joint Conv Encoding.}
Starting from the preceding variant, we keep $\rho=1$ and replace the
two component-specific mappings with a convolutional encoder that
jointly processes the macro and dynamic inputs.
Writing the complete replacement encoder as
$\mathcal C_{\mathrm{joint},m}$, its input and output interface are
\begin{equation}
\begin{aligned}
\mathbf S^{(m)}
&=\operatorname{Concat}_{\mathrm{ch}}
  (\mathbf M^{(m)},\mathbf D^{(m)}),\\
(\mathbf J_1^{(m)},\mathbf J_2^{(m)})
&=\mathcal C_{\mathrm{joint},m}(\mathbf S^{(m)}),
\end{aligned}
\label{eq:abl_joint_encoder}
\end{equation}
where $\mathbf S^{(m)}\in\mathbb R^{L\times2C}$ and
$\mathbf J_1^{(m)},\mathbf J_2^{(m)}\in\mathbb R^{H\times C}$.
The two outputs occupy the original
$(\mathbf E_M^{(m)},\mathbf E_D^{(m)})$ interface slots, preserving
the downstream evidence dimensions and composite forecast construction.
Both outputs are computed from the concatenated input; they are no
longer restricted to separately encoding macro and dynamic components.
Distributional inference and the full objective remain unchanged.

\paragraph{Discussion.}
Disabling gating worsens every displayed metric.
Replacing the dedicated encoders further increases MSE on ETTh1,
ETTh2, ETTm1, and Weather, while slightly reducing it on ETTm2
($0.245\rightarrow0.244$).
The latter comparison evaluates component-aware encoding conditional
on $\rho=1$, since the two designs are removed progressively.
Taken together, these results support the encoding design motivated by
the distinct roles of macro trends and residual dynamics.

\subsection{Geometry-Guided Distributional Inference}

\paragraph{w/ Convex Gating.}
We retain the full evidence encoding design and replace the conditional
target distribution and expectation readout with an input-adaptive
convex combination:
\begin{equation}
\begin{aligned}
\boldsymbol a_{h,c}&=g_{\theta}(\mathbf e_{h,c}),\\
\widehat Y_{h,c}
&=\sum_{m\in\mathcal V}a_{h,c}^{(m)}U_{h,c}^{(m)},
\end{aligned}
\label{eq:abl_convex_readout}
\end{equation}
where $a_{h,c}^{(m)}\geq0$ and
$\sum_{m\in\mathcal V}a_{h,c}^{(m)}=1$.
The gate therefore uses the full aligned evidence to choose weights,
but the resulting forecast must lie within
$[U_{h,c}^{-},U_{h,c}^{+}]$ in Eq.~\eqref{eq:dynamic_bounds}.
This variant is trained using only $\mathcal L_{\mathrm{pred}}$.

\paragraph{w/ Direct MLP.}
We retain the same encoding design and replace distributional inference
with a scalar regression head:
\begin{equation}
\widehat Y_{h,c}=f_{\theta}(\mathbf e_{h,c}),
\qquad
f_{\theta}:\mathbb R^{2|\mathcal V|}\rightarrow\mathbb R.
\label{eq:abl_direct_readout}
\end{equation}
Here, $f_{\theta}$ is an MLP trained using only
$\mathcal L_{\mathrm{pred}}$.
It directly predicts the target value without a value-support
distribution or regional probability supervision, and its output can
lie outside the view-defined interval.

\paragraph{w/o Geometry Supervision.}
We set $\lambda_{\mathrm{geo}}=0$ in Eq.~\eqref{eq:joint_loss}.
The ordered support $\mathcal Z$, conditional distribution
$q_{h,c}$ in Eq.~\eqref{eq:support_distribution}, and expectation
readout in Eq.~\eqref{eq:expectation_readout} are all retained.
Thus, the objective becomes $\mathcal L=\mathcal L_{\mathrm{pred}}$,
with no supervision on the regional probability allocation in
Eq.~\eqref{eq:region_prob}.
This intervention isolates the contribution of
$\mathcal L_{\mathrm{geo}}$ within the same distributional
inference architecture.

\end{document}